\documentclass[sigconf]{acmart}

\usepackage{amsmath}
\usepackage{booktabs}
\usepackage{adjustbox}
\usepackage{multirow}
\usepackage{placeins}
\usepackage{bm}
\providecommand{\best}[1]{\bm{#1}}
\providecommand{\second}[1]{\underline{#1}}
\usepackage{pifont}

\usepackage[ruled,vlined]{algorithm2e}

\newcommand{\cmark}{\ding{51}}
\newcommand{\xmark}{\ding{55}}

\AtBeginDocument{%
  }

\copyrightyear{2027}
\acmYear{2027}
\setcopyright{cc}
\setcctype{by}
\acmConference[KDD 2027]{Proceedings of the 33rd ACM SIGKDD Conference on Knowledge Discovery and Data Mining V.1}{August 1--5, 2027}{San Jose, CA, USA.}
\acmBooktitle{Proceedings of the 33rd ACM SIGKDD Conference on Knowledge Discovery and Data Mining V.1 (KDD 2027), August 1--5, 2027, San Jose, CA, USA}
\acmISBN{979-8-4007-3134-1/2027/08}
\acmDOI{10.1145/3862868.3871208}
\begin{document}

\title{Query-Structured Diffusion for Irregular Multivariate Time Series Forecasting}

\author{Haokai Wang}
\orcid{0009-0004-4751-759X}
\email{haokaiwang@mail.ustc.edu.cn}
\affiliation{%
  \institution{University of Science and Technology of China}
  \city{Hefei}
  \state{Anhui}
  \country{China}
}

\author{Chang Fang}
\orcid{0009-0005-2041-327X}
\email{changfang@mail.ustc.edu.cn}
\affiliation{%
  \institution{University of Science and Technology of China}
  \city{Hefei}
  \state{Anhui}
  \country{China}
}

\author{Wangqiu Zhou}
\orcid{0000-0002-2915-4324}
\email{rafazwq@hfut.edu.cn}
\affiliation{%
  \institution{Hefei University of Technology}
  \city{Hefei}
  \state{Anhui}
  \country{China}
}

\author{Jun Jia}
\orcid{0000-0002-5424-4284}
\email{jiajun0302@sjtu.edu.cn}
\affiliation{%
  \institution{Shanghai Jiao Tong University}
  \city{Shanghai}
  \country{China}
}

\author{Qi Song}
\orcid{0000-0002-1726-7858}
\authornote{Corresponding author}
\email{qisong09@ustc.edu.cn}
\affiliation{%
  \institution{University of Science and Technology of China}
  \city{Hefei}
  \state{Anhui}
  \country{China}
}

\author{Xiangyang Li}
\orcid{0000-0002-6070-6625}
\email{xiangyangli@ustc.edu.cn}
\affiliation{%
  \institution{University of Science and Technology of China}
  \city{Hefei}
  \state{Anhui}
  \country{China}
}

\renewcommand{\shortauthors}{Haokai Wang et al.}

\begin{abstract}
  Probabilistic forecasting of irregular multivariate time series (IMTS) is crucial in healthcare and climate science, while most existing methods are designed for deterministic prediction and remain limited in modeling predictive uncertainty. Diffusion models provide a natural generative framework, but existing regular-grid or latent-space formulations may distort irregular temporal structure, introduce redundant grid locations, or make forecasts dependent on latent reconstruction quality. Direct query-value diffusion instead preserves physical time intervals and keeps generated samples aligned with future queries. However, this formulation presents two challenges: incorporating irregular time gaps and variable structure into the forward noising process and reducing prediction discrepancies during joint reverse generation. To address these challenges, we propose Query-Structured Diffusion (QSDiff), a probabilistic diffusion framework operating directly in the raw irregular future query-value space. Specifically, Scale-Aware Continuous Noise correlates perturbations based on physical time gaps and variable structure, with the correlation scale adapted across diffusion stages. Query-Subset Consistency Regularization uses the denoised prediction from the full query set as a reference to align predictions from randomly sampled query subsets at shared queries, promoting consistent predictions during joint reverse generation. Extensive experiments on multiple real-world datasets demonstrate that QSDiff achieves overall state-of-the-art performance in both deterministic and probabilistic forecasting. Our code is available at \url{https://github.com/khwhk/QSDiff}.
\end{abstract}



\maketitle

\section{Introduction}
Irregular multivariate time series (IMTS) are widely observed in healthcare monitoring, climate observation, environmental sensing, human activity analysis, and industrial systems \cite{shukla2020survey, wang2025survey, wang2023accurate}. Unlike regularly sampled time series, IMTS are collected at non-uniform timestamps, with asynchronous measurements and missing values across variables. Therefore, IMTS forecasting requires modeling complex temporal dependencies and cross-variable relationships, while also characterizing physical time intervals and irregular sampling patterns \cite{zhang2024irregular, de2019gru}. Accurate forecasting is important for clinical early warning, climate risk analysis, and proactive decision-making.

Most existing IMTS forecasting methods are primarily designed for deterministic prediction. Recent studies have improved the representation of irregular observations through adaptive patching, graph modeling, or attention mechanisms, and have achieved strong point forecasting performance \cite{liu2026rethinking, luo2025hi, liu2026astgi, zhang2023warpformer}. However, these methods usually output a single future trajectory or conditional mean, making it difficult to characterize multiple plausible futures in high-uncertainty scenarios. For example, the same sparse ICU history may be followed by either gradual stabilization or rapid deterioration, whereas a single mean prediction cannot represent both outcomes or quantify deterioration risk. Therefore, how to perform probabilistic forecasting directly on raw irregular time series remains an important problem \cite{yalavarthi2025probabilistic, yalavarthi2026reliable}.

\begin{figure}
    \centering
    \includegraphics[width=1\linewidth]{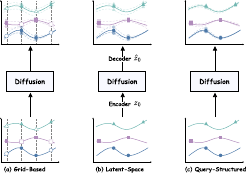}
    \caption{Comparison of diffusion target spaces for IMTS forecasting. (a) Grid-based diffusion adds pseudo-grid locations to clean targets and generates samples on the grid. (b) Latent-space diffusion encodes targets, performs diffusion in latent space, and reconstructs samples with a decoder. (c) Query-structured diffusion directly models clean targets and forecast samples at the original irregular queries, preserving their time-variable structure.}
    \label{fig:diffusion_formulations}
\end{figure}

Diffusion models \cite{ho2020denoising} provide a natural generative framework for probabilistic forecasting, as they can learn complex conditional distributions through reverse denoising and generate multiple possible future samples \cite{rasul2021autoregressive, shen2023non}. However, most existing time-series diffusion methods are designed for regularly sampled time series \cite{li2024transformer, shen2024multi, ye2025nonstationary}. Applying these methods to IMTS generally requires mapping irregular observations and prediction targets onto fixed time grids or pseudo-grids, with mask-based formulations further converting forecasting into conditional imputation \cite{tashiro2021csdi, liu2026vidforensics}. This defines the diffusion process on a predefined regular time-variable grid rather than directly on the original irregular data, as shown in Figure~\ref{fig:diffusion_formulations}(a). The forward noise does not directly reflect the original time intervals, while reverse denoising must process many grid locations that do not correspond to actual observations or prediction targets. Recent work such as LLapDiff \cite{you2026latent} instead performs diffusion in a learned latent trajectory space with stability-constrained dynamics (Figure~\ref{fig:diffusion_formulations}(b)), but its pretrained encoder--decoder may introduce a representation bottleneck and make final forecasts dependent on latent reconstruction quality. These limitations raise a more direct question: can diffusion forecasting directly model the target values at irregular query points from raw observations, without constructing regular time grids or introducing an intermediate latent target space? Figure~\ref{fig:diffusion_formulations}(c) shows this query-structured formulation.

Realizing this query-based formulation, however, presents two key challenges in noise modeling and reverse generation. \textbf{First, how can the forward noising process incorporate the irregular time intervals between future queries and their variable structure?} Standard diffusion independently perturbs each query value with isotropic Gaussian noise, regardless of its timestamp and variable. Although effective on regularly sampled time series, such noise ignores query structure and cannot reflect local correlations shaped by irregular time gaps or coordinated variations across timestamps and variables. \textbf{Second, during reverse generation, how can the same query receive consistent predictions when evaluated alone or within a joint forecast?} Under standard isotropic noising, perturbations are independent during noising, whereas the reverse denoising model jointly updates noisy query values to learn temporal and cross-variable dependencies among irregular IMTS queries. These interactions recur across reverse steps, so the predictive distribution of a query may vary with the other queries generated jointly, resulting in discrepancies between individual and joint forecasts. 

To this end, we propose \textbf{Q}uery-\textbf{S}tructured \textbf{Diff}usion (QSDiff), a probabilistic diffusion framework that directly operates on raw irregular query sets. To address the noise-modeling challenge, we design Scale-Aware Continuous Noise, which correlates perturbations according to physical time gaps between same-variable queries. It adapts the correlation scale across diffusion stages, capturing broader temporal variations at high-noise levels and local details at low-noise levels. Depending on dataset characteristics, an optional Low-Rank Query Residual complements this temporal structure with a few shared factors that capture coordinated variations across variables. To address the reverse-generation challenge, we introduce Query-Subset Consistency Regularization. It uses the denoised prediction from the full query set as a reference \cite{liu2026omniverifier} and aligns randomly sampled subset predictions at shared queries. This encourages consistent predictions for the same query between subsets and the full set, reducing discrepancies arising from joint reverse generation. A deterministic query-wise prior mean further guides reverse denoising, reducing the search space while preserving point and probabilistic forecasting performance. We conduct experiments on multiple real-world datasets and verify the effectiveness of QSDiff from both deterministic forecasting and probabilistic forecasting perspectives.

Our main contributions are summarized as follows:
\begin{itemize}
    \item We propose Query-Structured Diffusion (QSDiff), a probabilistic forecasting framework that performs diffusion directly in the raw irregular future query-value space, avoiding both regular-grid construction and target latent compression.
    
    \item We design Scale-Aware Continuous Noise, which incorporates physical time intervals and diffusion-stage-dependent temporal scales into the forward diffusion process. Depending on dataset characteristics, it can be augmented with an optional Low-Rank Query Residual to capture shared uncertainty across queries.
    
    \item We introduce Query-Subset Consistency Regularization to promote cross-configuration consistency for overlapping queries under variations in query cardinality, timestamp distribution, and variable composition.
    
    \item We conduct extensive experiments on multiple datasets. The results show that QSDiff achieves overall state-of-the-art performance in both deterministic and probabilistic forecasting. 
\end{itemize}

\section{Related Work}
\subsection{Irregular Time Series Forecasting}
Existing methods for IMTS modeling and forecasting mainly follow two directions: characterizing irregular temporal information and learning structured temporal and cross-variable dependencies. In the former direction, GRU-D \cite{che2018recurrent} uses time gaps and missingness patterns, while mTAN \cite{shukla2021multi} learns representations from asynchronous observations through multi-time attention. Continuous-time models, including Latent ODE \cite{rubanova2019latent}, Neural CDE \cite{kidger2020neural}, and ContiFormer \cite{chen2023contiformer}, directly use timestamps to model latent dynamics. Recent methods increasingly adopt structured representations \cite{zhang2026omniverifier}. Warpformer \cite{zhang2023warpformer} performs adaptive warping for multi-scale modeling, while tPatchGNN \cite{zhang2024irregular} and Hi-Patch \cite{luo2025hi} combine patching with graph structures to capture local and multi-scale dependencies. GraFITi \cite{yalavarthi2024grafiti} formulates forecasting as graph edge prediction, whereas HyperIMTS
\cite{li_HyperIMTSHypergraphNeural_2025} models irregular observations using temporal and variable hyperedges. APN \cite{liu2026rethinking}, ASTGI \cite{liu2026astgi}, and ReIMTS
\cite{li_LearningRecursiveMultiScale_2026} further improve forecasting through adaptive patching, spatio-temporal interactions, and irregularity-aware multi-scale representations. Most of these methods focus on deterministic forecasting. Recent studies have also explored probabilistic IMTS forecasting. ProFITi
\cite{yalavarthi2025probabilistic} models joint predictive distributions over irregular future queries, while MOSES
\cite{yalavarthi2026reliable} further addresses marginalization
consistency through flow-based modeling. These studies extend IMTS forecasting beyond point prediction, while diffusion-based forecasting at irregular future queries remains less explored.

\subsection{Diffusion Models for Time Series}
Diffusion models have recently been applied to time series forecasting, generation, and imputation. TimeGrad \cite{rasul2021autoregressive} introduces diffusion models into autoregressive forecasting by conditioning future distributions on historical hidden states, while CSDI \cite{tashiro2021csdi} formulates forecasting through conditional imputation. Later methods such as DiffusionTS \cite{yuan2024diffusionts}, TSDiff \cite{kollovieh2023predict}, mrDiff \cite{shen2024multi}, and TMDM \cite{li2024transformer} improve time-series diffusion through frequency-domain structures, self-guidance, multi-scale modeling, and conditional priors. For irregular time series, DSPD \cite{bilovs2023modeling} models multivariate trajectories with continuous stochastic-process noise, but represents future targets as complete multivariate vectors at shared timestamps. Grid/mask methods convert raw irregular observations into regular time-variable matrices before diffusion, while LLapDiff \cite{you2026latent} models latent target trajectories with structured dynamics. Overall, most existing irregular time series diffusion methods still define the diffusion process over complete trajectories at shared timestamps, regularized representations, or latent representation spaces, while diffusion forecasting directly over asynchronous future query values remains underexplored.

\begin{figure*}[t]
    \centering
    \includegraphics[width=\linewidth]{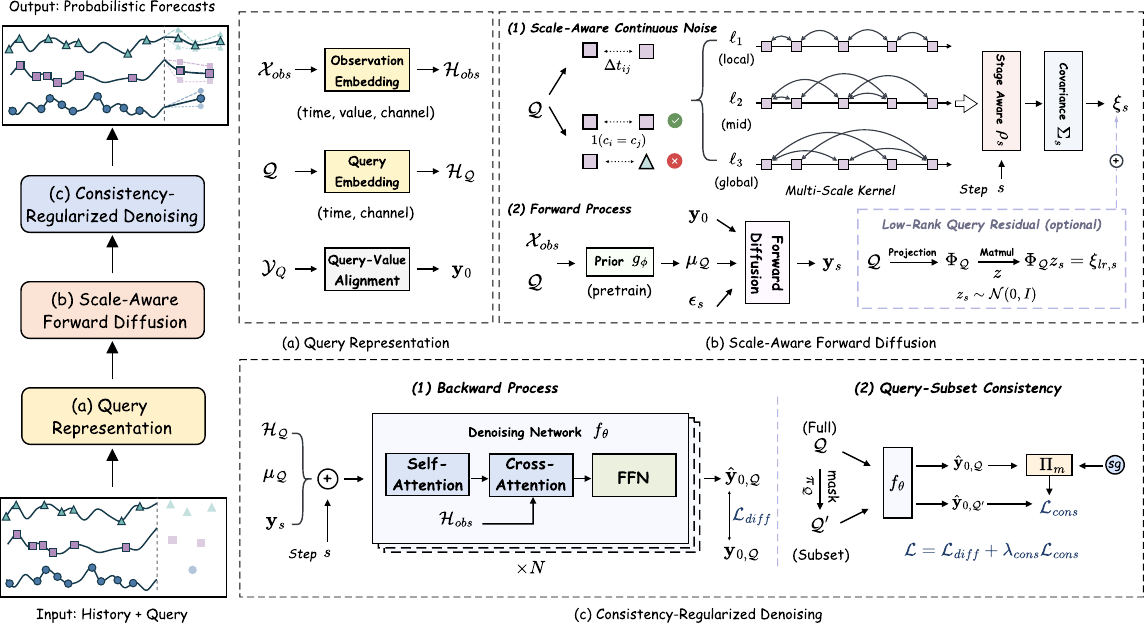}
    \caption{Overview of QSDiff. (a) Query Representation with Query-Value Alignment. (b) Scale-Aware Forward Diffusion with an optional Low-Rank Query Residual. (c) Consistency-Regularized Denoising with Query-Subset Consistency.}
    \label{fig:framework}
\end{figure*}

\section{Methodology}

\subsection{Problem Definition}
\label{sec:problem_definition}

Given an irregular multivariate time series sample, the historical observations are represented as a set of observed points: \begin{equation} 
\mathcal{X}_{\mathrm{obs}}=\{(t_i,c_i,x_i)\}_{i=1}^{I}, 
\end{equation} 
where \(I\) is the number of observed points in the historical window, and \(t_i\in\mathbb{R}\), \(c_i\in\{1,\dots,C\}\), and \(x_i\in\mathbb{R}\) denote the timestamp, variable index, and observed value of the \(i\)-th observation, respectively.

The forecasting targets are specified by a future query set
\(\mathcal{Q}=\{q_j\}_{j=1}^{K}\), where
\(q_j=(t_j^q,c_j^q)\) consists of a future timestamp \(t_j^q\) and a
target variable index \(c_j^q\). The associated query-value set is:
\begin{equation}
\mathcal{Y}_{\mathcal{Q}}
=
\left\{
(q_j,y_j)
\right\}_{j=1}^{K},
\end{equation}
where \(y_j\in\mathbb{R}\) is the target value associated with query
\(q_j\), and \(K\) is the number of future queries.

Given \(\mathcal{X}_{\mathrm{obs}}\) and \(\mathcal{Q}\), probabilistic
IMTS forecasting aims to learn
\(p_\theta(\mathcal{Y}_{\mathcal{Q}}
\mid\mathcal{X}_{\mathrm{obs}},\mathcal{Q})\).

\subsection{Structure Overview}
As illustrated in Figure~\ref{fig:framework}, QSDiff consists of three components: (a) Query Representation, (b) Scale-Aware Forward Diffusion, and (c) Consistency-Regularized Denoising. Query Representation separately encodes raw historical observations and future time-variable queries while aligning target values with ordered query slots. Scale-Aware Forward Diffusion constructs stage-dependent structured noise from physical time gaps between queries. Finally, the denoising network progressively recovers future query values conditioned on historical observations, while Query-Subset Consistency Regularization reduces prediction discrepancies across query configurations.

\subsection{Query Representation}
\label{sec:query_representation}

QSDiff separately represents the historical observations and future queries while sharing the time and channel encoders between the two branches.

\textbf{Observation and query encoding.}
Let \((t_i,c_i,x_i)\) denote an observation in
\(\mathcal{X}_{\mathrm{obs}}\). Its timestamp, variable index, and
observed value are processed by a Time Encoding \(E_t\), a Channel
Embedding \(E_c\), and a Value Encoder \(E_x\), respectively. Each component is implemented using a Multi-Layer Perceptron (MLP). Their outputs are concatenated and projected by an observation MLP to obtain the historical representation:
\begin{equation}
\mathbf{h}^{\mathrm{obs}}_i
=
F_{\mathrm{obs}}
\left(
E_t(t_i)
\oplus
E_c(c_i)
\oplus
E_x(x_i)
\right),
\end{equation}
where \(\oplus\) denotes vector concatenation. Applying this operation to all historical observations produces
\(\mathcal{H}_{\mathrm{obs}}
=
\{\mathbf{h}^{\mathrm{obs}}_i\}_{i=1}^{I}\).

Each future query \(q_j=(t_j^q,c_j^q)\) contains a timestamp and a target variable index. QSDiff reuses the Time Encoding \(E_t\) and Channel Embedding \(E_c\), and applies a query MLP to obtain the query representation:
\begin{equation}
\mathbf{h}^{q}_j
=
F_q
\left(
E_t(t_j^q)
\oplus
E_c(c_j^q)
\right).
\end{equation}
Applying this operation to all future queries produces
\(\mathcal{H}_{\mathcal{Q}}
=
\{\mathbf{h}^{q}_j\}_{j=1}^{K}\).

\textbf{Query-value alignment.}
Since \(\mathcal{Y}_{\mathcal{Q}}\) is represented as a set, its
values must be aligned with the ordered query slots used by the
diffusion model. QSDiff applies query-value alignment to obtain:
\begin{equation}
\mathbf{y}_0
=
\operatorname{Align}
\left(
\mathcal{Y}_{\mathcal{Q}},
\mathcal{Q}
\right)
=
(y_{0,1},\ldots,y_{0,K})^\top,
\end{equation}
where \(y_{0,j}\) is the target value associated with query \(q_j\).
The vector \(\mathbf{y}_0\) denotes the clean query-value state at
diffusion step \(0\). Therefore,
\(\mathcal{H}_{\mathcal{Q}}\),
\(\mathbf{y}_0\),
\(\boldsymbol{\mu}_{\mathcal{Q}}\), and all subsequent noisy and
denoised states follow the same query ordering. For mini-batch
processing, padded query positions are handled using a query mask.

\subsection{Scale-Aware Forward Diffusion}
\label{sec:continuous_noise}

QSDiff constructs structured perturbations from physical time gaps between future queries, adjusts their temporal correlation range across diffusion stages, and optionally supplements the forward noise with an explicit low-rank cross-channel covariance component.

\textbf{Stage-Aware Scale Factor.}
Let \(s\in\{1,\ldots,S\}\) denote the diffusion step and
\(\beta_s\in(0,1)\) the noise schedule. We define
\(\alpha_s=1-\beta_s\),
\(\bar{\alpha}_s=\prod_{u=1}^{s}\alpha_u\), and
\(\bar{\alpha}_0=1\). QSDiff adjusts the temporal
correlation range according to the accumulated noise level
\(1-\bar{\alpha}_s\):
\begin{equation}
\rho_s
=
\rho_{\min}
+
(\rho_{\max}-\rho_{\min})
(1-\bar{\alpha}_s),
\end{equation}
where
\(0<\rho_{\min}\leq\rho_{\max}\)
specify the minimum and maximum scale factors, respectively. At
high-noise stages, \(\rho_s\) approaches \(\rho_{\max}\) and produces
broader temporal correlations. At low-noise stages, it approaches
\(\rho_{\min}\) and focuses correlations on temporally nearby queries.

\textbf{Multi-Scale Kernel and Query Covariance.}
Let \(\Delta t_{ij}=|t_i^q-t_j^q|\) denote the physical time gap between the \(i\)-th and \(j\)-th future queries. QSDiff constructs their temporal correlation using the following Multi-Scale Kernel:
\begin{equation}
k_s(\Delta t_{ij})
=
\sum_{r=1}^{R}
w_r
\exp
\left(
-\frac{\Delta t_{ij}}{\ell_r\rho_s}
\right),
\end{equation}
where \(R\) is the number of temporal scales,
\(\ell_r>0\) is the \(r\)-th temporal correlation length, and
\(w_r\geq0\) is its mixture weight, with
\(\sum_{r=1}^{R}w_r=1\). Short correlation lengths characterize local variations between nearby timestamps, while longer correlation lengths cover wider temporal ranges. The factor \(\rho_s\) jointly rescales these correlation lengths at each diffusion step.

Based on this kernel, the covariance between two future queries is defined as:
\begin{equation}
\label{eq:query_covariance}
\boldsymbol{\Sigma}_s[i,j]
=
\mathbf{1}(c_i^q=c_j^q)
k_s(\Delta t_{ij})
+
\sigma_{\mathrm{jitter}}^2
\mathbf{1}(i=j),
\end{equation}
where \(\sigma_{\mathrm{jitter}}^2>0\) is a diagonal jitter term for
numerical stability. Accordingly, the newly injected perturbation at
step \(s\) follows
\(\boldsymbol{\xi}_s
\sim\mathcal{N}(\mathbf{0},\boldsymbol{\Sigma}_s)\),
whose channel-wise block covariance correlates queries from the same
variable according to their continuous time gaps while assigning zero
covariance between different variables in this component.

\textbf{Low-Rank Query Residual.}
The covariance above models temporal correlations within each
variable. To further supplement the forward perturbations with explicit cross-variable structure, a
factor encoder maps the query time, channel, and same-variable
historical gap and density into a factor matrix
\(\boldsymbol{\Phi}_{\mathcal{Q}}\in\mathbb{R}^{K\times d}\), where
\(d\) denotes the low-rank dimension. At each diffusion step \(s\), a Gaussian factor vector \(\mathbf{z}_s\)
is independently sampled and shared across all queries. The low-rank
residual is defined as:
\begin{equation}
\label{eq:low_rank_residual}
\boldsymbol{\xi}_{\mathrm{lr},s}
=
\frac{
\boldsymbol{\Phi}_{\mathcal{Q}}\mathbf{z}_s
}{
\sqrt{d}
},
\qquad
\mathbf{z}_s
\sim
\mathcal{N}
\left(
\mathbf{0},
\mathbf{I}
\right).
\end{equation}
Each row of \(\boldsymbol{\Phi}_{\mathcal{Q}}\) determines how the
corresponding query responds to the shared factor vector, thereby adding
an explicit low-rank cross-channel covariance term to the forward
perturbation. Using the diffusion noise level
\(\nu_s=1-\bar{\alpha}_s\), the residual is combined with the
step-wise perturbation as:
\begin{equation}
\label{eq:composite_noise}
\boldsymbol{\xi}_s
\leftarrow
\frac{
\boldsymbol{\xi}_s
+
\sqrt{\lambda_{\mathrm{LR}}\nu_s}\,
\boldsymbol{\xi}_{\mathrm{lr},s}
}{
\sqrt{1+\lambda_{\mathrm{LR}}\nu_s}
},
\end{equation}
where \(\lambda_{\mathrm{LR}}\) controls the contribution of the
low-rank residual. For notational simplicity, \(\boldsymbol{\xi}_s\) is overwritten by
the composite perturbation in Eq.~\eqref{eq:composite_noise}. The normalization moderates changes in the overall noise magnitude across diffusion stages. Since the benefit of this optional component is dataset-dependent, the
following derivations and algorithms describe the base QSDiff with
\(\lambda_{\mathrm{LR}}=0\). The corresponding covariance extension and dataset-wise activation analysis are provided in Appendices~\ref{app:low_rank_derivation} and~\ref{app:low_rank_analysis}, respectively.

\textbf{Forward process.}
Given the historical observations and future queries, a pretrained
deterministic forecaster produces the query-wise prior mean
\(\boldsymbol{\mu}_{\mathcal{Q}}
=
g_\phi(\mathcal{X}_{\mathrm{obs}},\mathcal{Q})\),
where
\(\boldsymbol{\mu}_{\mathcal{Q}}\in\mathbb{R}^{K}\)
follows the same query ordering as \(\mathbf{y}_0\).

Conditioned on \(\mathcal{Q}\), a new perturbation
\(\boldsymbol{\xi}_s\) is independently sampled at each diffusion
step. This defines the prior-centered forward process as a Markov
chain:
\begin{equation}
\label{eq:forward_markov}
q\left(
\mathbf{y}_{1:S}
\mid
\mathbf{y}_0,
\boldsymbol{\mu}_{\mathcal{Q}},
\mathcal{Q}
\right)
=
\prod_{s=1}^{S}
q\left(
\mathbf{y}_s
\mid
\mathbf{y}_{s-1},
\boldsymbol{\mu}_{\mathcal{Q}},
\mathcal{Q}
\right).
\end{equation}
Each transition is defined as:
\begin{equation}
\label{eq:forward_transition}
q\left(
\mathbf{y}_s
\mid
\mathbf{y}_{s-1},
\boldsymbol{\mu}_{\mathcal{Q}},
\mathcal{Q}
\right)
=
\mathcal{N}\left(
\sqrt{\alpha_s}\mathbf{y}_{s-1}
+
(1-\sqrt{\alpha_s})
\boldsymbol{\mu}_{\mathcal{Q}},
\beta_s\boldsymbol{\Sigma}_s
\right).
\end{equation}
Using
\(\sqrt{\beta_s}\boldsymbol{\xi}_s\)
as the noise added at step \(s\), the accumulated perturbation
\(\boldsymbol{\epsilon}_s\) and its covariance \(\mathbf{V}_s\)
satisfy:
\begin{equation}
\label{eq:marginal_covariance}
\begin{gathered}
\boldsymbol{\epsilon}_0=\mathbf{0},
\qquad
\boldsymbol{\epsilon}_s
=
\sqrt{\alpha_s}\boldsymbol{\epsilon}_{s-1}
+
\sqrt{\beta_s}\boldsymbol{\xi}_s,
\\[2pt]
\mathbf{V}_0=\mathbf{0},
\qquad
\mathbf{V}_s
=
\alpha_s\mathbf{V}_{s-1}
+
\beta_s\boldsymbol{\Sigma}_s.
\end{gathered}
\end{equation}
Since the step-wise perturbations are independent Gaussian vectors,
the accumulated perturbation follows
\(\mathcal{N}(\mathbf{0},\mathbf{V}_s)\).

The noisy state at step \(s\) can therefore be sampled directly from
\(\mathbf{y}_0\):
\begin{equation}
\label{eq:forward_sample}
\mathbf{y}_s
=
\sqrt{\bar{\alpha}_s}\mathbf{y}_0
+
(1-\sqrt{\bar{\alpha}_s})
\boldsymbol{\mu}_{\mathcal{Q}}
+
\boldsymbol{\epsilon}_s.
\end{equation}
As the diffusion step increases, the mean moves from the clean query
values toward the query-wise prior, while the covariance evolves
according to \(\mathbf{V}_s\).

\subsection{Consistency-Regularized Denoising}
\label{sec:consistency_denoising}

\textbf{Query-conditioned denoising network.}
Let \(f_\theta\) denote the query-conditioned denoising network, implemented with a Transformer architecture \cite{vaswani2017attention}. It takes the noisy query values, query representations, historical representations, query-wise prior mean, and diffusion step as inputs. For the full query set, the clean query-value prediction is defined as:
\begin{equation}
\label{eq:full_denoising}
\hat{\mathbf{y}}_{0,\mathcal{Q}}
=
f_\theta
\left(
\mathbf{y}_s,
\mathcal{H}_{\mathcal{Q}},
\mathcal{H}_{\mathrm{obs}},
\boldsymbol{\mu}_{\mathcal{Q}},
s
\right).
\end{equation}

\textbf{Query-subset consistency.}
Let \(\pi_{\mathcal{Q}}\in(0,1]\) denote the query retention
probability. Each mask entry is independently sampled as
\(m_j\sim\operatorname{Bernoulli}(\pi_{\mathcal{Q}})\), forming a
binary mask \(\mathbf{m}\in\{0,1\}^{K}\). Empty subsets are rejected
and resampled, ensuring \(|\mathcal{Q}'|\geq1\). The corresponding
query subset is
\(\mathcal{Q}'=\Pi_{\mathbf{m}}(\mathcal{Q})\), where
\(\Pi_{\mathbf{m}}(\cdot)\) selects the query positions indicated by
\(\mathbf{m}\). The query-aligned inputs of the subset branch are
obtained using the same projection:
\begin{equation}
\label{eq:subset_projection}
\mathbf{y}_{s,\mathcal{Q}'}=\Pi_{\mathbf{m}}(\mathbf{y}_s),\quad
\mathcal{H}_{\mathcal{Q}'}=\Pi_{\mathbf{m}}(\mathcal{H}_{\mathcal{Q}}),\quad
\boldsymbol{\mu}_{\mathcal{Q}'}=\Pi_{\mathbf{m}}(\boldsymbol{\mu}_{\mathcal{Q}}).
\end{equation}
Using these projected inputs, the subset prediction is defined as:
\begin{equation}
\label{eq:subset_denoising}
\hat{\mathbf{y}}_{0,\mathcal{Q}'}
=
f_\theta
\left(
\mathbf{y}_{s,\mathcal{Q}'},
\mathcal{H}_{\mathcal{Q}'},
\mathcal{H}_{\mathrm{obs}},
\boldsymbol{\mu}_{\mathcal{Q}'},
s
\right).
\end{equation}
The consistency loss aligns this prediction with the projected
full-query prediction:
\begin{equation}
\label{eq:consistency_loss}
\mathcal{L}_{\mathrm{cons}}
=
\frac{1}{|\mathcal{Q}'|}
\left\|
\hat{\mathbf{y}}_{0,\mathcal{Q}'}
-
\mathrm{sg}
\left(
\Pi_{\mathbf{m}}
\left(
\hat{\mathbf{y}}_{0,\mathcal{Q}}
\right)
\right)
\right\|_2^2,
\end{equation}
where
\(|\mathcal{Q}'|=\sum_{j=1}^{K}m_j\)
and \(\mathrm{sg}(\cdot)\) denotes the stop-gradient operation. This objective serves as an empirical cross-configuration regularizer rather than guaranteeing exact marginalization consistency of the induced predictive distributions.

\textbf{Backward process.}
The one-step posterior induced by the forward process is defined as:
\begin{equation}
\label{eq:backward_posterior}
q\left(
\mathbf{y}_{s-1}
\mid
\mathbf{y}_s,
\mathbf{y}_0,
\boldsymbol{\mu}_{\mathcal{Q}},
\mathcal{Q}
\right)
=
\mathcal{N}\left(
\widetilde{\boldsymbol{\mu}}_s,
\widetilde{\mathbf{V}}_s
\right).
\end{equation}
The posterior mean is written as:
\begin{equation}
\label{eq:reverse_posterior}
\widetilde{\boldsymbol{\mu}}_s
=
\boldsymbol{\Gamma}_{0,s}\mathbf{y}_0
+
\boldsymbol{\Gamma}_{1,s}\mathbf{y}_s
+
\boldsymbol{\Gamma}_{2,s}
\boldsymbol{\mu}_{\mathcal{Q}}.
\end{equation}
The coefficients and posterior covariance are defined as:
\begin{equation}
\label{eq:posterior_parameters}
\begin{gathered}
\boldsymbol{\Gamma}_{0,s}
=
\sqrt{\bar{\alpha}_{s-1}}\,
\beta_s\boldsymbol{\Sigma}_s\mathbf{V}_s^{-1},
\qquad
\boldsymbol{\Gamma}_{1,s}
=
\sqrt{\alpha_s}\,
\mathbf{V}_{s-1}\mathbf{V}_s^{-1},
\\[3pt]
\boldsymbol{\Gamma}_{2,s}
=
\mathbf{I}
-
\boldsymbol{\Gamma}_{0,s}
-
\boldsymbol{\Gamma}_{1,s},
\qquad
\widetilde{\mathbf{V}}_s
=
\mathbf{V}_{s-1}
-
\alpha_s\mathbf{V}_{s-1}
\mathbf{V}_s^{-1}\mathbf{V}_{s-1}.
\end{gathered}
\end{equation}
All covariance sampling and linear solves are implemented using
Cholesky factorization. The denoising network parameterizes \(p_\theta\) to approximate this
posterior by replacing \(\mathbf{y}_0\) with
\(\hat{\mathbf{y}}_{0,\mathcal{Q}}\):
\begin{equation}
\label{eq:learned_reverse}
\begin{gathered}
p_\theta\left(
\mathbf{y}_{s-1}
\mid
\mathbf{y}_s,
\mathcal{X}_{\mathrm{obs}},
\mathcal{Q}
\right)
=
\mathcal{N}\left(
\widetilde{\boldsymbol{\mu}}_{\theta,s},
\widetilde{\mathbf{V}}_s
\right),
\\[3pt]
\widetilde{\boldsymbol{\mu}}_{\theta,s}
=
\boldsymbol{\Gamma}_{0,s}
\hat{\mathbf{y}}_{0,\mathcal{Q}}
+
\boldsymbol{\Gamma}_{1,s}\mathbf{y}_s
+
\boldsymbol{\Gamma}_{2,s}
\boldsymbol{\mu}_{\mathcal{Q}}.
\end{gathered}
\end{equation}

\subsection{Training and Inference}
\label{sec:training_inference}

The denoising network is trained using a direct clean query-value
denoising objective:
\begin{equation}
\label{eq:diff_loss}
\mathcal{L}_{\mathrm{diff}}
=
\mathbb{E}_{s,\boldsymbol{\epsilon}_s}
\left[
\frac{1}{K}
\left\|
\hat{\mathbf{y}}_{0,\mathcal{Q}}
-
\mathbf{y}_0
\right\|_2^2
\right].
\end{equation}
Combining the denoising loss with the query-subset consistency loss, the complete training objective is defined as:
\begin{equation}
\label{eq:overall_loss}
\mathcal{L}
=
\mathcal{L}_{\mathrm{diff}}
+
\lambda_{\mathrm{cons}}
\mathcal{L}_{\mathrm{cons}},
\end{equation}
where \(\lambda_{\mathrm{cons}}\) controls the weight of consistency regularization.

During inference, when \(\bar{\alpha}_S\) is sufficiently close to
zero, the terminal noisy state is initialized from the query-wise
prior distribution:
\begin{equation}
\label{eq:terminal_state}
\mathbf{y}_S
\sim
\mathcal{N}
\left(
\boldsymbol{\mu}_{\mathcal{Q}},
\mathbf{V}_S
\right).
\end{equation}
Starting from \(\mathbf{y}_S\), QSDiff iteratively applies the learned
reverse process to generate a future query-value prediction. The complete training and inference procedures are summarized in Algorithms~\ref{alg:qs_training} and~\ref{alg:qs_inference}, respectively.

\section{Experiments}
\begin{table*}[t]
\centering
\caption{Deterministic forecasting results on IMTS datasets. Lower is better.}
\label{tab:mse_mae_results}
\setlength{\tabcolsep}{2.5pt}
\renewcommand{\arraystretch}{1.05}
\footnotesize
\resizebox{\textwidth}{!}{%
\begin{tabular}{@{}c l cc cc cc cc@{}}
\toprule
& \multirow{2}{*}{\textbf{Models}}
& \multicolumn{2}{c}{\textbf{HumanActivity}}
& \multicolumn{2}{c}{\textbf{MIMIC}}
& \multicolumn{2}{c}{\textbf{PhysioNet'12}}
& \multicolumn{2}{c}{\textbf{USHCN}} \\
\cmidrule(lr){3-4}
\cmidrule(lr){5-6}
\cmidrule(lr){7-8}
\cmidrule(lr){9-10}
&
& \textbf{MSE} & \textbf{MAE}
& \textbf{MSE} & \textbf{MAE}
& \textbf{MSE} & \textbf{MAE}
& \textbf{MSE} & \textbf{MAE} \\
\midrule

\multirow{7}{*}{\rotatebox{90}{Regular}}
& PatchTST 
& $0.0765 \pm 0.0022$ & $0.1763 \pm 0.0045$
& $0.5788 \pm 0.0070$ & $0.4715 \pm 0.0041$
& $0.3395 \pm 0.0007$ & $0.3916 \pm 0.0009$
& $0.2595 \pm 0.0443$ & $0.3561 \pm 0.0470$ \\

& iTransformer 
& $0.0904 \pm 0.0046$ & $0.2017 \pm 0.0046$
& $0.5814 \pm 0.0064$ & $0.4806 \pm 0.0019$
& $0.3914 \pm 0.0025$ & $0.4383 \pm 0.0023$
& $0.2579 \pm 0.0148$ & $0.3343 \pm 0.0105$ \\

& TimeMixer 
& $0.0598 \pm 0.0025$ & $0.1561 \pm 0.0049$
& $0.5130 \pm 0.0052$ & $0.4427 \pm 0.0035$
& $0.3229 \pm 0.0014$ & $0.3764 \pm 0.0019$
& $0.3360 \pm 0.1420$ & $0.3797 \pm 0.0828$ \\

& TimeGrad 
& $0.0828 \pm 0.0055$ & $0.1906 \pm 0.0111$
& $0.7959 \pm 0.0477$ & $0.5356 \pm 0.0141$
& $0.4292 \pm 0.0110$ & $0.4309 \pm 0.0033$
& $0.2481 \pm 0.0556$ & $0.3029 \pm 0.0358$ \\

& CSDI 
& $2.0671 \pm 0.1869$ & $1.0185 \pm 0.0754$
& $0.7854 \pm 0.0218$ & $0.5663 \pm 0.0083$
& $0.5541 \pm 0.0179$ & $0.5300 \pm 0.0117$
& $0.3050 \pm 0.0535$ & $0.3918 \pm 0.0543$ \\

& DiffusionTS 
& $0.0534 \pm 0.0013$ & $0.1371 \pm 0.0026$
& $0.6861 \pm 0.0537$ & $0.5082 \pm 0.0072$
& $0.3906 \pm 0.0110$ & $0.4155 \pm 0.0064$
& $0.6686 \pm 0.0791$ & $0.5547 \pm 0.0261$ \\

& TMDM 
& $0.1106 \pm 0.0114$ & $0.2451 \pm 0.0116$
& $0.5432 \pm 0.0085$ & $0.4696 \pm 0.0025$
& $0.3763 \pm 0.0085$ & $0.4318 \pm 0.0088$
& $0.2699 \pm 0.0327$ & $0.3074 \pm 0.0161$ \\

\midrule

\multirow{15}{*}{\rotatebox{90}{Irregular}}


& mTAN 
& $0.0853 \pm 0.0026$ & $0.2070 \pm 0.0044$
& $0.9330 \pm 0.0438$ & $0.6547 \pm 0.0138$
& $0.3742 \pm 0.0025$ & $0.4241 \pm 0.0017$
& $0.6569 \pm 0.1783$ & $0.5316 \pm 0.0333$ \\

& NeuralFlows 
& $0.1685 \pm 0.0072$ & $0.3113 \pm 0.0083$
& $0.6592 \pm 0.0047$ & $0.5314 \pm 0.0027$
& $0.4049 \pm 0.0031$ & $0.4460 \pm 0.0027$
& $0.4168 \pm 0.0429$ & $0.3353 \pm 0.0075$ \\

& CRU 
& $0.1409 \pm 0.0086$ & $0.2652 \pm 0.0131$
& $0.6547 \pm 0.0042$ & $0.5239 \pm 0.0023$
& $0.6183 \pm 0.0022$ & $0.5781 \pm 0.0019$
& $0.2381 \pm 0.0211$ & $0.3200 \pm 0.0207$ \\

& GNeuralFlow
& $0.2478 \pm 0.0404$ & $0.3720 \pm 0.0271$
& $0.9607 \pm 0.0369$ & $0.6527 \pm 0.0150$
& $0.8584 \pm 0.0932$ & $0.6845 \pm 0.0353$
& $0.2496 \pm 0.0356$ & $0.3328 \pm 0.0222$ \\

& GRU-D 
& $0.1696 \pm 0.0313$ & $0.3101 \pm 0.0257$
& $0.5246 \pm 0.0070$ & $0.4572 \pm 0.0041$
& $0.3418 \pm 0.0024$ & $0.3997 \pm 0.0011$
& $0.2713 \pm 0.0066$ & $0.2966 \pm 0.0038$ \\

& Raindrop 
& $0.0936 \pm 0.0085$ & $0.2155 \pm 0.0119$
& $0.5115 \pm 0.0058$ & $0.4426 \pm 0.0033$
& $0.3452 \pm 0.0011$ & $0.4024 \pm 0.0007$
& $0.1943 \pm 0.0079$ & $0.2928 \pm 0.0065$ \\

& tPatchGNN 
& $0.0454 \pm 0.0027$ & $0.1279 \pm 0.0070$
& $0.4603 \pm 0.0067$ & $0.4035 \pm 0.0033$
& $0.3089 \pm 0.0017$ & $0.3658 \pm 0.0022$
& $0.2326 \pm 0.0680$ & $0.2853 \pm 0.0201$ \\

& Warpformer 
& $0.0448 \pm 0.0009$ & $0.1229 \pm 0.0014$
& $0.4516 \pm 0.0034$ & $0.3986 \pm 0.0027$
& $0.3075 \pm 0.0025$ & $0.3636 \pm 0.0018$
& $\second{0.1845 \pm 0.0030}$ & $0.2719 \pm 0.0032$ \\

& GraFITi 
& $0.0418 \pm 0.0003$ & $0.1145 \pm 0.0007$
& $0.4092 \pm 0.0118$ & $0.3757 \pm 0.0040$
& $0.3030 \pm 0.0009$ & $\second{0.3602 \pm 0.0005}$
& $0.1852 \pm 0.0019$ & $0.2745 \pm 0.0081$ \\

& Hi-Patch 
& $0.0481 \pm 0.0006$ & $0.1257 \pm 0.0015$
& $0.4811 \pm 0.0038$ & $0.4160 \pm 0.0022$
& $0.3165 \pm 0.0026$ & $0.3745 \pm 0.0013$
& $0.2277 \pm 0.0109$ & $0.2846 \pm 0.0086$ \\

& HyperIMTS 
& $\second{0.0414 \pm 0.0002}$ & $\second{0.1140 \pm 0.0001}$
& $\second{0.3900 \pm 0.0032}$ & $\second{0.3698 \pm 0.0017}$
& $\second{0.2998 \pm 0.0005}$ & $0.3604 \pm 0.0010$
& $0.1886 \pm 0.0248$ & $0.2720 \pm 0.0095$ \\

& APN 
& $0.0441 \pm 0.0006$ & $0.1229 \pm 0.0019$
& $0.4483 \pm 0.0006$ & $0.3961 \pm 0.0014$
& $0.3128 \pm 0.0004$ & $0.3652 \pm 0.0009$
& $0.1904 \pm 0.0228$ & $0.2795 \pm 0.0056$ \\

& ProFITi
& $0.0470 \pm 0.0030$ & $0.1225 \pm 0.0103$
& $0.5269 \pm 0.0526$ & $0.4082 \pm 0.0193$
& $0.3483 \pm 0.0097$ & $0.3776 \pm 0.0035$
& $0.2077 \pm 0.0194$ & $\second{0.2695 \pm 0.0084}$ \\

& MOSES
& $0.2422 \pm 0.0044$ & $0.1157 \pm 0.0042$
& $0.9045 \pm 0.0783$ & $0.5967 \pm 0.0397$
& $0.3847 \pm 0.0126$ & $0.4129 \pm 0.0085$
& $0.2784 \pm 0.0127$ & $0.3543 \pm 0.0129$ \\

& LLapDiff 
& $0.2620 \pm 0.0559$ & $0.3705 \pm 0.0426$
& $0.8801 \pm 0.0070$ & $0.6170 \pm 0.0083$
& $0.6322 \pm 0.0046$ & $0.5953 \pm 0.0027$
& $0.2707 \pm 0.0230$ & $0.3208 \pm 0.0141$ \\

\midrule

& \textbf{QSDiff (Ours)}
& $\best{0.0412 \pm 0.0002}$ & $\best{0.1139 \pm 0.0004}$
& $\best{0.3863 \pm 0.0011}$ & $\best{0.3694 \pm 0.0005}$
& $\best{0.2995 \pm 0.0003}$ & $\best{0.3601 \pm 0.0011}$
& $\best{0.1711 \pm 0.0062}$ & $\best{0.2665 \pm 0.0135}$ \\

\bottomrule
\end{tabular}%
}
\end{table*}

\subsection{Setup}
\textbf{Datasets.}
To evaluate QSDiff on irregular multivariate time series forecasting, we conduct experiments on four public IMTS datasets: MIMIC \cite{johnson2016mimic}, PhysioNet'12 \cite{silva2012predicting}, HumanActivity \cite{rubanova2019latent}, and USHCN \cite{menne2015long}. These datasets cover healthcare, biomechanics, and climate domains, and differ in variable dimensionality, sequence length, and observation density. All datasets are split into training, validation, and test sets with a ratio of 80\%, 10\%, and 10\%, respectively. Detailed descriptions of the datasets are provided in Appendix~\ref{app:datasets}.

\textbf{Baselines.}
We compare QSDiff with representative baseline models from four categories: 
(1) regular deterministic forecasting models, including PatchTST \cite{Yuqietal-2023-PatchTST}, iTransformer \cite{liu2024itransformer}, and TimeMixer \cite{wang2024timemixer}; 
(2) regular probabilistic or diffusion-based models, including TimeGrad \cite{rasul2021autoregressive}, CSDI \cite{tashiro2021csdi}, DiffusionTS \cite{yuan2024diffusionts}, and TMDM \cite{li2024transformer}; 
(3) irregular deterministic IMTS models, including mTAN \cite{shukla2021multi}, GRU-D \cite{che2018recurrent}, Raindrop \cite{zhang2021graph}, Warpformer \cite{zhang2023warpformer}, tPatchGNN \cite{zhang2024irregular}, GraFITi \cite{yalavarthi2024grafiti}, Hi-Patch \cite{luo2025hi}, HyperIMTS \cite{li_HyperIMTSHypergraphNeural_2025}, and APN \cite{liu2026rethinking}; 
and (4) irregular probabilistic or continuous-time models, including NeuralFlows \cite{bilovs2021neural}, CRU \cite{schirmer2022modeling}, GNeuralFlow \cite{mercatali2024graph}, ProFITi
\cite{yalavarthi2025probabilistic}, MOSES
\cite{yalavarthi2026reliable}, and LLapDiff \cite{you2026latent}. We additionally construct HyperIMTS-Gaussian to assess whether the
probabilistic gains of QSDiff mainly arise from its deterministic prior.
This baseline uses the frozen HyperIMTS prediction as the mean and
independently samples each query value from a Gaussian distribution
whose variable-specific residual variance is estimated on the
validation set.

\begin{table*}[t]
\centering
\caption{Probabilistic forecasting results on IMTS datasets. Lower is better.}
\label{tab:crps_results}
\setlength{\tabcolsep}{2.5pt}
\renewcommand{\arraystretch}{1.05}
\footnotesize
\resizebox{\textwidth}{!}{%
\begin{tabular}{@{}c l cc cc cc cc@{}}
\toprule
& \multirow{2}{*}{\textbf{Models}}
& \multicolumn{2}{c}{\textbf{HumanActivity}}
& \multicolumn{2}{c}{\textbf{MIMIC}}
& \multicolumn{2}{c}{\textbf{PhysioNet'12}}
& \multicolumn{2}{c}{\textbf{USHCN}} \\
\cmidrule(lr){3-4}
\cmidrule(lr){5-6}
\cmidrule(lr){7-8}
\cmidrule(lr){9-10}
&
& \textbf{CRPS} & \textbf{CRPS}$_{\mathrm{sum}}$
& \textbf{CRPS} & \textbf{CRPS}$_{\mathrm{sum}}$
& \textbf{CRPS} & \textbf{CRPS}$_{\mathrm{sum}}$
& \textbf{CRPS} & \textbf{CRPS}$_{\mathrm{sum}}$ \\
\midrule

\multirow{4}{*}{\rotatebox{90}{Regular}}
& TimeGrad
& $0.1448 \pm 0.0048$ & $0.2937 \pm 0.0189$
& $0.4126 \pm 0.0094$ & $1.1023 \pm 0.0445$
& $0.3213 \pm 0.0037$ & $1.2265 \pm 0.0237$
& $0.2288 \pm 0.0222$ & $0.2426 \pm 0.0227$ \\

& CSDI
& $0.7207 \pm 0.0605$ & $2.2122 \pm 0.1953$
& $0.3864 \pm 0.0068$ & $1.1490 \pm 0.0186$
& $0.3566 \pm 0.0060$ & $1.5374 \pm 0.0318$
& $0.2189 \pm 0.0208$ & $0.2370 \pm 0.0242$ \\

& DiffusionTS
& $0.1239 \pm 0.0024$ & $0.2200 \pm 0.0040$
& $0.4536 \pm 0.0056$ & $1.1508 \pm 0.0295$
& $0.3424 \pm 0.0090$ & $1.2656 \pm 0.0256$
& $0.4987 \pm 0.0290$ & $0.5318 \pm 0.0308$ \\

& TMDM
& $0.1904 \pm 0.0084$ & $0.3692 \pm 0.0275$
& $0.3433 \pm 0.0029$ & $0.9297 \pm 0.0108$
& $0.3148 \pm 0.0041$ & $1.2037 \pm 0.0434$
& $0.2322 \pm 0.0145$ & $0.2464 \pm 0.0162$ \\

\midrule

\multirow{7}{*}{\rotatebox{90}{Irregular}}
& NeuralFlows
& $0.3112 \pm 0.0058$ & $0.5648 \pm 0.0104$
& $0.5267 \pm 0.0047$ & $1.3814 \pm 0.0127$
& $0.4441 \pm 0.0032$ & $1.6247 \pm 0.0101$
& $0.3262 \pm 0.0081$ & $0.3579 \pm 0.0075$ \\

& CRU
& $0.3168 \pm 0.0125$ & $0.5576 \pm 0.0251$
& $0.4497 \pm 0.0031$ & $1.1092 \pm 0.0067$
& $0.4799 \pm 0.0091$ & $1.5987 \pm 0.0072$
& $0.3674 \pm 0.0274$ & $0.3841 \pm 0.0290$ \\

& GNeuralFlow
& $0.3453 \pm 0.0254$ & $0.5355 \pm 0.0455$
& $0.6295 \pm 0.0181$ & $1.6233 \pm 0.0042$
& $0.6680 \pm 0.0353$ & $1.7919 \pm 0.0651$
& $0.2959 \pm 0.0252$ & $0.3125 \pm 0.0262$ \\

& ProFITi
& $\second{0.0959 \pm 0.0077}$ & $\second{0.1848 \pm 0.0143}$
& $\second{0.3011 \pm 0.0117}$ & $\second{0.8617 \pm 0.0317}$
& $\second{0.2769 \pm 0.0022}$ & $\second{1.1378 \pm 0.0160}$
& $\second{0.1814 \pm 0.0045}$ & $\second{0.1928 \pm 0.0047}$ \\

& MOSES
& $0.1782 \pm 0.0021$ & $0.3155 \pm 0.0064$
& $0.4204 \pm 0.0292$ & $1.0843 \pm 0.0752$
& $0.2992 \pm 0.0062$ & $1.1465 \pm 0.0154$
& $0.2182 \pm 0.0053$ & $0.2313 \pm 0.0063$ \\

& LLapDiff
& $0.2736 \pm 0.0324$ & $0.5044 \pm 0.0509$
& $0.4950 \pm 0.0061$ & $1.2247 \pm 0.0133$
& $0.4819 \pm 0.0031$ & $1.3023 \pm 0.0110$
& $0.2569 \pm 0.0176$ & $0.2702 \pm 0.0187$ \\

& HyperIMTS-Gaussian
& $0.0997 \pm 0.0020$ & $0.1895 \pm 0.0009$
& $0.3162 \pm 0.0025$ & $0.9212 \pm 0.0036$
& $0.2884 \pm 0.0003$ & $1.1428 \pm 0.0022$
& $0.2128 \pm 0.0034$ & $0.2231 \pm 0.0020$ \\

\midrule

& \textbf{QSDiff (Ours)}
& $\best{0.0841 \pm 0.0018}$ & $\best{0.1680 \pm 0.0008}$
& $\best{0.2873 \pm 0.0033}$ & $\best{0.7983 \pm 0.0086}$
& $\best{0.2676 \pm 0.0014}$ & $\best{1.0765 \pm 0.0340}$
& $\best{0.1797 \pm 0.0034}$ & $\best{0.1913 \pm 0.0038}$ \\

\bottomrule
\end{tabular}%
}
\end{table*}

\textbf{Implementation details.}
All experiments are conducted on an NVIDIA GeForce RTX 4090 24GB GPU. We use the same data splits and evaluation protocol across all datasets, select the checkpoint with the best validation performance for testing, and repeat each experiment over five random seeds to report the mean and standard deviation. Models are optimized with Adam \cite{kingma2014adam} for at most 200 epochs, with early stopping patience of 10. For QSDiff, a frozen pretrained HyperIMTS model is used to produce the query-wise prior mean. At test time, 25 forecast samples are generated for each instance. The
sample mean is used for MSE and MAE. Probabilistic forecasting is evaluated using CRPS \cite{matheson1976scoring} and CRPS$_{\mathrm{sum}}$ \cite{salinas2019high}. We additionally report the Energy Score
\cite{gneiting2007strictly} and QICE
\cite{han2022card} to evaluate multivariate distribution quality and
marginal calibration, with QICE reported as a percentage. Further implementation and additional experiments are provided in Appendices~\ref{app:experimental_details} and~\ref{app:additional_experiments}, respectively.

\subsection{Main Results}
Tables~\ref{tab:mse_mae_results} and~\ref{tab:crps_results} present the overall deterministic and probabilistic forecasting results. QSDiff achieves state-of-the-art performance in both deterministic and probabilistic forecasting. For deterministic forecasting, QSDiff obtains the lowest MSE and MAE across all four datasets, and further reduces MSE and MAE on USHCN by 7.26\% and 1.11\% over the previous best results. Compared with regular forecasting models that rely on fixed-grid representations, QSDiff directly operates on the target values associated with future queries, avoiding the redundancy from regularization, padding, and observation masks, as well as the loss of temporal interval information. For probabilistic forecasting, QSDiff reduces the CRPS/CRPS$_{\mathrm{sum}}$ error by 5.47\% on average over the second-best methods and consistently outperforms the query-based flow models ProFITi and MOSES across all four datasets. Against HyperIMTS-Gaussian, which adds independent Gaussian uncertainty
to the same frozen prior, QSDiff reduces CRPS and
CRPS$_{\mathrm{sum}}$ by 11.89\% and 11.19\% on average. This indicates
that its gains extend beyond the deterministic prior and simple Gaussian
uncertainty. Unlike diffusion approaches based on regularized representations or latent state spaces, QSDiff directly generates values at irregular future queries, preserving their alignment with target timestamps and variables.

Table~\ref{tab:es_qice_results} further evaluates predictive distribution quality and calibration. QSDiff achieves the lowest Energy Score across all four datasets, indicating that its generated samples better capture the true multivariate target distribution, while also obtaining the lowest QICE on three datasets. On MIMIC, its QICE is slightly higher than those of MOSES and ProFITi, possibly because high dimensionality and uneven observation density make marginal calibration across variables more difficult.

\begin{table}[t]
\centering
\caption{Energy Score and QICE results on IMTS datasets. Lower is better.}
\label{tab:es_qice_results}
\setlength{\tabcolsep}{1.8pt}
\renewcommand{\arraystretch}{1.08}
\footnotesize
\begin{tabular*}{\columnwidth}{@{\extracolsep{\fill}}llcc@{}}
\toprule
\textbf{Dataset}
& \textbf{Model}
& \textbf{Energy Score}
& \textbf{QICE} \\
\midrule

\multirow{4}{*}{\textbf{HumanActivity}}
& ProFITi
& $\second{0.7030 \pm 0.0033}$
& $1.5465 \pm 0.0871$ \\
& MOSES
& $1.2128 \pm 0.0164$
& $\second{0.6892 \pm 0.0801}$ \\
& TMDM
& $1.2513 \pm 0.0723$
& $4.0519 \pm 0.4527$ \\
& \textbf{QSDiff}
& $\best{0.6877 \pm 0.0005}$
& $\best{0.6249 \pm 0.1161}$ \\

\midrule

\multirow{4}{*}{\textbf{MIMIC}}
& ProFITi
& $1.9203 \pm 0.7429$
& $\second{1.0728 \pm 0.2111}$ \\
& MOSES
& $1.8577 \pm 0.0683$
& $\best{1.0406 \pm 0.0703}$ \\
& TMDM
& $\second{1.5509 \pm 0.0043}$
& $1.2067 \pm 0.1534$ \\
& \textbf{QSDiff}
& $\best{1.3292 \pm 0.0111}$
& $1.1052 \pm 0.4641$ \\

\midrule

\multirow{4}{*}{\textbf{PhysioNet'12}}
& ProFITi
& $\second{1.7272 \pm 0.0094}$
& $0.9025 \pm 0.0713$ \\
& MOSES
& $1.8328 \pm 0.0381$
& $\second{0.8960 \pm 0.0647}$ \\
& TMDM
& $1.8306 \pm 0.0216$
& $1.4408 \pm 0.2459$ \\
& \textbf{QSDiff}
& $\best{1.6679 \pm 0.0010}$
& $\best{0.8473 \pm 0.0163}$ \\

\midrule

\multirow{4}{*}{\textbf{USHCN}}
& ProFITi
& $\second{0.4438 \pm 0.0128}$
& $5.1346 \pm 0.1554$ \\
& MOSES
& $0.5294 \pm 0.0066$
& $5.3008 \pm 0.4276$ \\
& TMDM
& $0.5441 \pm 0.0281$
& $\second{3.8591 \pm 0.3187}$ \\
& \textbf{QSDiff}
& $\best{0.4435 \pm 0.0049}$
& $\best{3.7127 \pm 1.0175}$ \\

\bottomrule
\end{tabular*}
\end{table}

\subsection{Ablation Study}
To verify the effectiveness of the key designs in QSDiff, we construct three ablation variants for comparison, with results reported in Table~\ref{tab:ablation}. Specifically, (1) \textbf{w/o continuous noise} replaces the Scale-Aware Continuous Noise with standard i.i.d. Gaussian noise; (2) \textbf{w/o prior guidance} removes the query-wise prior mean, so the diffusion process is no longer guided by a deterministic prior prediction; and (3) \textbf{w/o query-subset consistency} removes the Query-Subset Consistency Regularization, without promoting prediction consistency across different query subsets.

As shown in Table~\ref{tab:ablation}, the full model achieves the lowest MSE and CRPS on all four datasets. Replacing Scale-Aware Continuous Noise with i.i.d. Gaussian noise consistently worsens performance, confirming the benefits of modeling query correlations based on physical time gaps and adapting the correlation scale across diffusion stages. Removing prior guidance also has a negative effect. Removing Query-Subset Consistency Regularization similarly degrades performance across datasets. The observed degradation indicates that aligning full-set and subset predictions improves robustness to changes in query configuration.

\begin{table}[t]
\centering
\caption{Ablation study of QSDiff on four datasets. Lower is better.}
\label{tab:ablation}
\setlength{\tabcolsep}{1.8pt}
\renewcommand{\arraystretch}{1.08}
\footnotesize
\begin{tabular*}{\columnwidth}{@{\extracolsep{\fill}}llcc@{}}
\toprule
\textbf{Dataset}
& \textbf{Variant}
& \textbf{MSE}
& \textbf{CRPS} \\
\midrule

\multirow{4}{*}{\textbf{HumanActivity}}
& Full
& $\best{0.0412 \pm 0.0002}$
& $\best{0.0841 \pm 0.0018}$ \\
& w/o cont. noise
& $0.0457 \pm 0.0006$
& $0.0909 \pm 0.0017$ \\
& w/o prior guid.
& $0.0436 \pm 0.0003$
& $0.0869 \pm 0.0014$ \\
& w/o query cons.
& $0.0425 \pm 0.0003$
& $0.0853 \pm 0.0008$ \\

\midrule

\multirow{4}{*}{\textbf{MIMIC}}
& Full
& $\best{0.3863 \pm 0.0011}$
& $\best{0.2873 \pm 0.0033}$ \\
& w/o cont. noise
& $0.4081 \pm 0.0079$
& $0.3081 \pm 0.0079$ \\
& w/o prior guid.
& $0.4324 \pm 0.0101$
& $0.3118 \pm 0.0021$ \\
& w/o query cons.
& $0.3955 \pm 0.0048$
& $0.3087 \pm 0.0026$ \\

\midrule

\multirow{4}{*}{\textbf{PhysioNet'12}}
& Full
& $\best{0.2995 \pm 0.0003}$
& $\best{0.2676 \pm 0.0014}$ \\
& w/o cont. noise
& $0.3176 \pm 0.0016$
& $0.2764 \pm 0.0017$ \\
& w/o prior guid.
& $0.3259 \pm 0.0077$
& $0.2795 \pm 0.0025$ \\
& w/o query cons.
& $0.3016 \pm 0.0019$
& $0.2897 \pm 0.0010$ \\

\midrule

\multirow{4}{*}{\textbf{USHCN}}
& Full
& $\best{0.1711 \pm 0.0062}$
& $\best{0.1797 \pm 0.0034}$ \\
& w/o cont. noise
& $0.1916 \pm 0.0102$
& $0.1919 \pm 0.0069$ \\
& w/o prior guid.
& $0.1794 \pm 0.0136$
& $0.2004 \pm 0.0145$ \\
& w/o query cons.
& $0.1765 \pm 0.0053$
& $0.1857 \pm 0.0107$ \\

\bottomrule
\end{tabular*}
\end{table}

\begin{table}[tb]
\centering
\caption{Ablation of the Scale-Aware Continuous Noise formulation on
USHCN. Lower is better.}
\label{tab:noise_formulation}
\setlength{\tabcolsep}{1.6pt}
\renewcommand{\arraystretch}{1.05}
\footnotesize
\begin{tabular*}{\columnwidth}{@{\extracolsep{\fill}}ccccc@{}}
\toprule
\multicolumn{3}{c}{\textbf{Noise Components}}
& \multirow{2}{*}{\textbf{MSE}}
& \multirow{2}{*}{\textbf{CRPS}} \\
\cmidrule(lr){1-3}
\textbf{Multi-Scale}
& \textbf{Stage-Aware}
& \textbf{Low-Rank}
&
& \\
\midrule

\xmark
& \xmark
& \xmark
& $0.1904 \pm 0.0130$
& $0.2230 \pm 0.0163$ \\

\cmark
& \xmark
& \xmark
& $0.1874 \pm 0.0144$
& $0.1911 \pm 0.0179$ \\

\cmark
& \cmark
& \xmark
& $0.1819 \pm 0.0135$
& $0.1884 \pm 0.0104$ \\

\cmark
& \cmark
& \cmark
& $\best{0.1711 \pm 0.0062}$
& $\best{0.1797 \pm 0.0034}$ \\

\bottomrule
\end{tabular*}
\end{table}

Table~\ref{tab:noise_formulation} ablates the components of
Scale-Aware Continuous Noise. The first row uses basic single-scale
continuous noise. Successively adding the Multi-Scale Kernel, Stage-Aware mechanism, and Low-Rank component progressively reduces MSE and CRPS on USHCN. The Multi-Scale Kernel captures correlations over different temporal ranges, the Stage-Aware mechanism adapts the correlation scale across diffusion stages, and the Low-Rank component further captures shared variations across queries. These results demonstrate the complementary roles of the three components. A dataset-wise analysis of the optional Low-Rank component is provided in Appendix~\ref{app:low_rank_analysis}.

Table~\ref{tab:cross_configuration_w1} evaluates Query-Subset Consistency Regularization using the average cross-configuration Wasserstein-1 distance \cite{peyre2019computational} across four IMTS datasets. This metric measures the discrepancy between predictive distributions at shared queries under the full query set and its retained subsets, with lower values indicating greater agreement between the corresponding predictive distributions. For each dataset, we report the average \(W_1\) over four query retention ratios, \(\pi_{\mathcal Q}\in\{0.25,0.50,0.75,0.90\}\), with 25 forecast samples per configuration and five random seeds. Across all four datasets and the evaluated retention ratios, QSDiff achieves lower \(W_1\) than the variant without consistency regularization. This demonstrates that the regularization helps reduce predictive distribution discrepancies induced by changes in query configuration.

\begin{table}[tb]
\centering
\caption{Average Cross-Configuration Wasserstein-1
over \(\pi_{\mathcal Q}\in\{0.25,0.50,0.75,0.90\}\)
on four datasets. Lower is better.}
\label{tab:cross_configuration_w1}
\setlength{\tabcolsep}{1.8pt}
\renewcommand{\arraystretch}{1.05}
\footnotesize
\begin{tabular*}{\columnwidth}{@{\extracolsep{\fill}}lccc@{}}
\toprule
\multirow{2}{*}{\textbf{Dataset}}
& \multicolumn{2}{c}{\textbf{Cross-Configuration \(W_1\)}}
& \multirow{2}{*}{\textbf{Reduction}} \\
\cmidrule(lr){2-3}
& \textbf{w/o Query Cons.}
& \textbf{QSDiff}
& \\
\midrule

\textbf{HumanActivity}
& $0.0507 \pm 0.0012$
& $0.0486 \pm 0.0005$
& $4.14\%$ \\

\textbf{MIMIC}
& $0.1394 \pm 0.0053$
& $0.1261 \pm 0.0059$
& $9.54\%$ \\

\textbf{PhysioNet'12}
& $0.0363 \pm 0.0021$
& $0.0337 \pm 0.0018$
& $7.16\%$ \\

\textbf{USHCN}
& $0.1058 \pm 0.0076$
& $0.0994 \pm 0.0080$
& $6.05\%$ \\

\bottomrule
\end{tabular*}
\end{table}

\subsection{Parameter Sensitivity}
\begin{figure}
    \centering
    \includegraphics[width=1\linewidth]{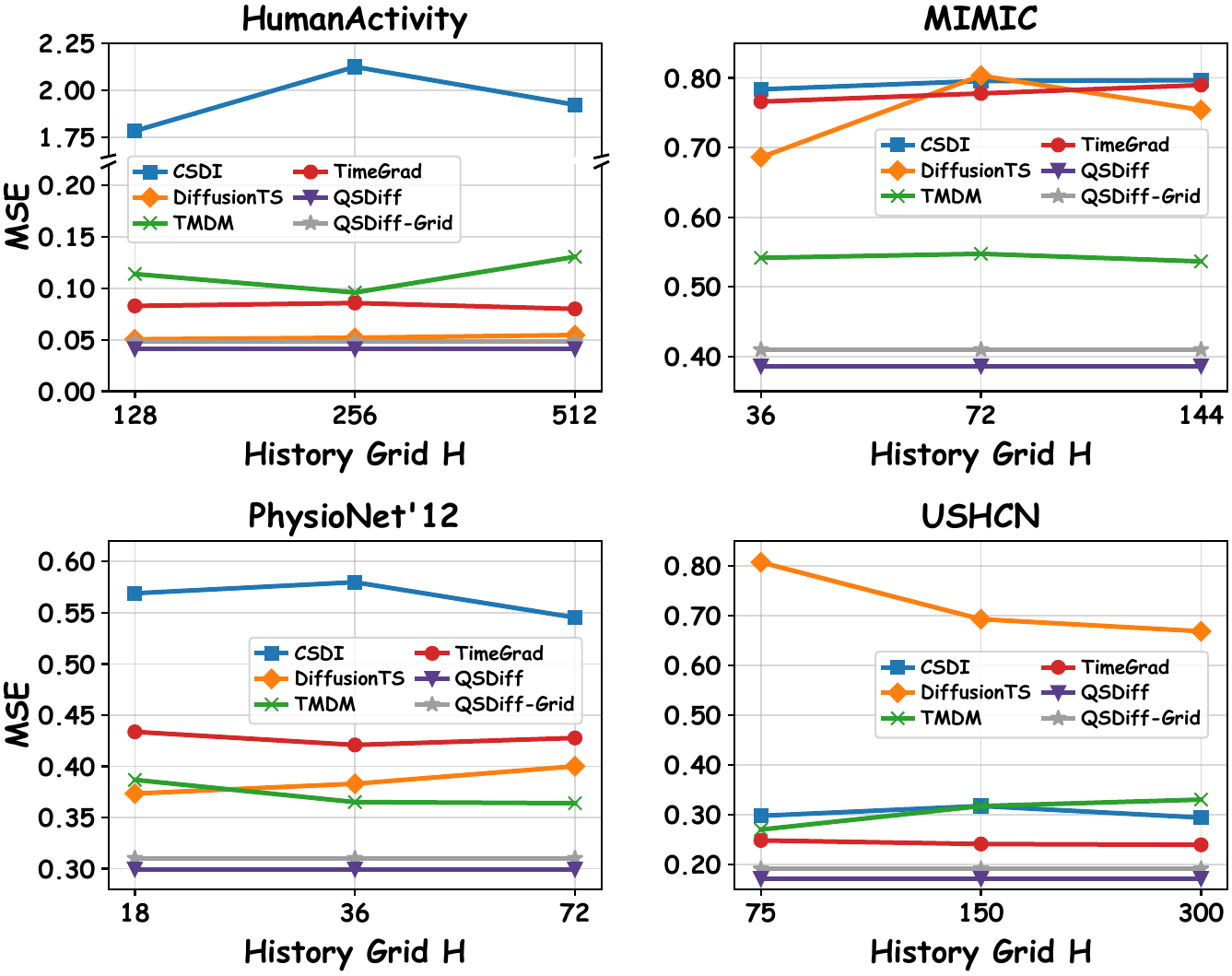}
    \caption{Comparison of QSDiff and fixed-grid diffusion baselines under different grid settings. QSDiff-Grid uses a fixed future grid, whereas
QSDiff requires no grid construction. }
    \label{fig:grid_sensitivity}
\end{figure}

\textbf{Grid sensitivity.} 
To evaluate grid dependence, we vary the history grid size \(H\) of
fixed-grid diffusion baselines from coarse to fine while keeping the
future grid fixed. We also include QSDiff-Grid, which uses the same fixed future grid as
the baselines while keeping all other QSDiff components unchanged. The results are shown in Figure~\ref{fig:grid_sensitivity}.

Preferred grid settings vary across datasets and architectures, making
grid size an additional data- and model-dependent hyperparameter.
QSDiff outperforms QSDiff-Grid on all four datasets. Since the two
variants differ only in future target representation, this controlled
comparison suggests that the gains partly arise from direct query-space
diffusion, which avoids grid selection and redundant masked locations
while preserving irregular temporal structure.

\textbf{Query-subset retention sensitivity.} 
The retention probability \(\pi_{\mathcal Q}\) controls the proportion of queries retained in each subset during consistency training. As reported in Table~\ref{tab:retention_sensitivity}, the best performance is obtained at \(\pi_{\mathcal Q}=0.50\) on HumanActivity and \(0.75\) on MIMIC.

An overly low retention probability provides insufficient query context, whereas an overly high one makes the subset too similar to the full query set, weakening the consistency constraint. A moderate retention probability therefore balances retaining query relationships with introducing meaningful variation in query configuration.

\begin{table}[tb]
\centering
\caption{Sensitivity to the query retention probability \(\pi_{\mathcal Q}\) used in query-subset consistency. Lower is better.}
\label{tab:retention_sensitivity}
\setlength{\tabcolsep}{1.8pt}
\renewcommand{\arraystretch}{1.05}
\footnotesize
\begin{tabular*}{\columnwidth}{@{\extracolsep{\fill}}lccc@{}}
\toprule
\textbf{Dataset}
& \textbf{Retention \(\boldsymbol{\pi}_{\mathcal Q}\)}
& \textbf{MSE}
& \textbf{CRPS} \\
\midrule

\multirow{4}{*}{\textbf{HumanActivity}}
& $0.25$
& $0.0415 \pm 0.0002$
& $0.0907 \pm 0.0010$ \\

& $0.50$
& $\best{0.0412 \pm 0.0002}$
& $\best{0.0841 \pm 0.0018}$ \\

& $0.75$
& $0.0416 \pm 0.0002$
& $0.0891 \pm 0.0014$ \\

& $0.90$
& $0.0421 \pm 0.0003$
& $0.0914 \pm 0.0013$ \\

\midrule

\multirow{4}{*}{\textbf{MIMIC}}
& $0.25$
& $0.3997 \pm 0.0051$
& $0.3091 \pm 0.0037$ \\

& $0.50$
& $0.4029 \pm 0.0074$
& $0.3116 \pm 0.0041$ \\

& $0.75$
& $\best{0.3863 \pm 0.0011}$
& $\best{0.2873 \pm 0.0033}$ \\

& $0.90$
& $0.3974 \pm 0.0053$
& $0.3078 \pm 0.0036$ \\

\bottomrule
\end{tabular*}
\end{table}

\textbf{Forecast horizon sensitivity.}
To evaluate the effect of the forecast horizon, we vary the upper
bound on the number of future observation timestamps from 3 to 24
on MIMIC. For each of the five random seeds, we reuse the checkpoint
saved for that seed across all settings without retraining. The average and maximum numbers of effective queries under each setting are also summarized in Table~\ref{tab:forecast_horizon_sensitivity}. Since each timestamp may contain multiple valid variables, the number of effective queries can exceed the number of future timestamps.

As the timestamp limit increases, QSDiff needs to jointly model a larger set of future query-value pairs and their temporal relationships. Although MSE and CRPS increase by 25.55\% and 13.51\%, respectively, the same checkpoint remains applicable to query sets with up to 220 effective queries. This suggests that the query-based formulation provides flexibility in handling varying query cardinalities at inference time, while larger query sets introduce additional challenges for joint forecasting.

\begin{table}[tb]
\centering
\caption{Sensitivity to the forecast horizon on MIMIC with effective query counts. Lower is better.}
\label{tab:forecast_horizon_sensitivity}
\setlength{\tabcolsep}{1.8pt}
\renewcommand{\arraystretch}{1.05}
\footnotesize
\begin{tabular*}{\columnwidth}{@{\extracolsep{\fill}}ccccc@{}}
\toprule
\multirow{2}{*}{\shortstack{\textbf{Future}\\\textbf{Timestamps}}}
& \multicolumn{2}{c}{\textbf{Effective Queries}}
& \multicolumn{2}{c}{\textbf{QSDiff}} \\
\cmidrule(lr){2-3}
\cmidrule(lr){4-5}
& \textbf{Average}
& \textbf{Maximum}
& \textbf{MSE}
& \textbf{CRPS} \\
\midrule

$3$
& $10.88$
& $60$
& $0.3863 \pm 0.0011$
& $0.2873 \pm 0.0033$ \\

$6$
& $15.44$
& $93$
& $0.4008 \pm 0.0042$
& $0.2898 \pm 0.0057$ \\

$12$
& $20.90$
& $138$
& $0.4346 \pm 0.0049$
& $0.3049 \pm 0.0060$ \\

$24$
& $27.12$
& $220$
& $0.4850 \pm 0.0103$
& $0.3261 \pm 0.0072$ \\

\bottomrule
\end{tabular*}
\end{table}


\subsection{Efficiency Analysis}
\begin{figure}
    \centering
    \includegraphics[width=1\linewidth]{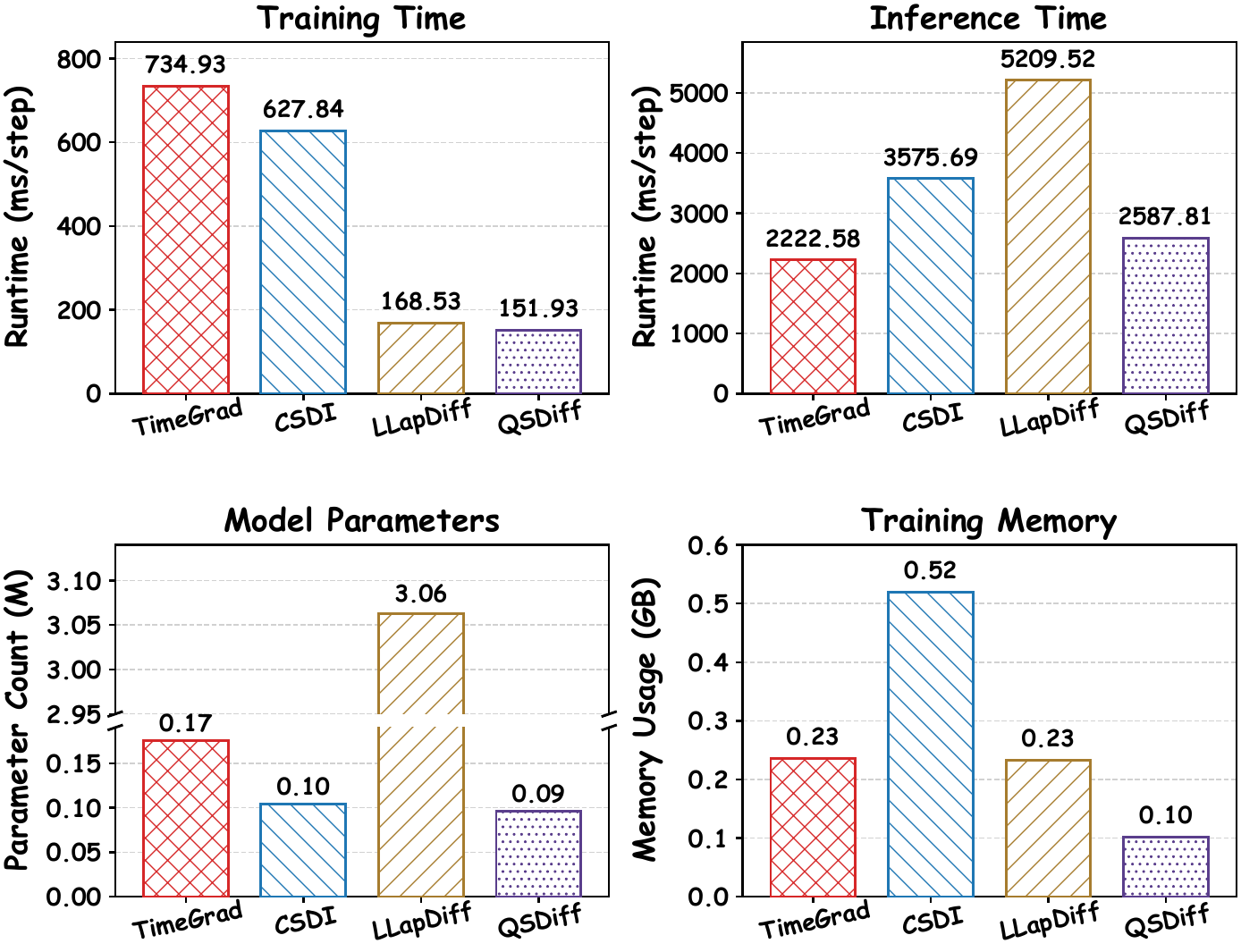}
    \caption{Computational efficiency comparison of QSDiff and three representative diffusion-based baselines on USHCN.}
    \label{fig:efficiency}
\end{figure}

\noindent\textbf{Computational cost.}
To evaluate computational efficiency, we compare the training time,
inference time, parameter count, and peak training memory of different
diffusion-based forecasting models on USHCN, with the batch size fixed
at 32. To isolate the computational overhead of QSDiff itself, we report the variant without external prior guidance in Figure~\ref{fig:efficiency}.

QSDiff has the lowest training time and the fewest parameters. Its
inference time is lower than those of CSDI and LLapDiff and only
slightly higher than that of TimeGrad. TimeGrad's slight advantage
mainly stems from its lighter per-step denoising and limited
autoregressive overhead under a short forecasting horizon. QSDiff
directly models raw historical observations and future queries,
reducing redundant representations from fixed grids, padding, and
observation masks. Unlike latent-space methods, it also avoids
additional target encoding and reconstruction. Together with its
competitive peak training memory and forecasting performance, these
results demonstrate that QSDiff achieves a favorable balance among
forecasting accuracy, model size, and computational cost.

\textbf{Query scalability.}
To further examine the computational scalability of QSDiff with
larger query sets, we compare inference time and peak allocated
memory under two query layouts on MIMIC: multi-query, which places
multiple variable queries at each timestamp, and single-query,
which places one query at each timestamp. For both layouts, we vary
the query set size \(K\) from 64 to 2048 while keeping the historical
observations fixed. Each setting uses 25 forecast samples and
20 reverse diffusion steps. Inference time is measured as the median
of three runs. The reported inference time and peak allocated memory include the forward pass of the frozen prior.

At each diffusion stage, kernel construction and Cholesky
factorization have computational complexities of \(O(RK^2)\)
and \(O(K^3)\), respectively, while covariance storage scales
as \(O(K^2)\), where \(R\) denotes the number of temporal scales.
As shown in Table~\ref{tab:query_scalability}, memory usage
increases with query set size, while inference time remains
relatively stable across most tested settings. The two layouts
exhibit comparable inference times, whereas the single-query
layout generally requires more memory, with the gap widening
for larger query sets. This suggests that computational costs
are influenced not only by the total number of queries but also
by their distribution across timestamps and variables.

\begin{table}[tb]
\centering
\caption{Inference time and peak allocated memory under different query layouts on MIMIC. Lower is better.}
\label{tab:query_scalability}
\setlength{\tabcolsep}{1.2pt}
\renewcommand{\arraystretch}{1.05}
\footnotesize
\begin{tabular*}{\columnwidth}{@{\extracolsep{\fill}}ccccc@{}}
\toprule
\multirow{2}{*}{\shortstack{\textbf{Query Set}\\\textbf{Size }$K$}}
& \multicolumn{2}{c}{\textbf{Multi-query}}
& \multicolumn{2}{c}{\textbf{Single-query}} \\
\cmidrule(lr){2-3}
\cmidrule(lr){4-5}
& \shortstack{\textbf{Inference}\\\textbf{Time (s)}}
& \shortstack{\textbf{Peak Mem.}\\\textbf{(MiB)}}
& \shortstack{\textbf{Inference}\\\textbf{Time (s)}}
& \shortstack{\textbf{Peak Mem.}\\\textbf{(MiB)}} \\
\midrule

$64$
& $1.7451$ & $28.83$
& $1.5414$ & $29.28$ \\

$128$
& $1.5449$ & $30.49$
& $1.5488$ & $31.41$ \\

$256$
& $1.5716$ & $34.65$
& $1.5574$ & $36.60$ \\

$512$
& $1.5809$ & $46.34$
& $1.5850$ & $50.75$ \\

$1024$
& $1.5895$ & $86.00$
& $1.6076$ & $97.70$ \\

$2048$
& $2.1840$ & $284.93$
& $2.1854$ & $305.00$ \\

\bottomrule
\end{tabular*}
\end{table}

\section{Conclusion}
This paper addresses probabilistic forecasting for irregular multivariate time series by proposing Query-Structured Diffusion (QSDiff). QSDiff defines diffusion directly in the raw irregular future query-value space, avoiding fixed-grid construction and target latent compression while keeping generated samples aligned with future queries. Scale-Aware Continuous Noise constructs correlated perturbations from physical time gaps and adapts the correlation scale across diffusion stages, while Query-Subset Consistency Regularization aligns full-set and subset predictions at shared queries to reduce prediction discrepancies during joint generation. Extensive experiments on multiple public IMTS datasets demonstrate overall state-of-the-art performance in both deterministic and probabilistic forecasting, with ablation and efficiency analyses further validating the effectiveness and practicality of QSDiff.

\begin{acks}
The research was partially supported by Anhui Provincial Science and Technology Innovation Program 202523o09050015 and 202523o09050019 and the China National Natural Science Foundation with No. 92567301 and 62132018.
\end{acks}

\bibliographystyle{ACM-Reference-Format}
\bibliography{sample-base}

\appendix

\section{Low-Rank Query Residual Extension}
\label{app:low_rank_derivation}

The optional Low-Rank Query Residual adds cross-channel covariance to the base query covariance. Conditioned on $\mathcal{X}_{\mathrm{obs}}$ and $\mathcal{Q}$, $\boldsymbol{\Phi}_{\mathcal{Q}}$ is deterministic and shared across diffusion steps, whereas $\mathbf{z}_s$ is independently sampled at each step and shared across queries. It is also independent of the base perturbation. Thus, the residual covariance is
\begin{equation}
\label{eq:lr_covariance}
\boldsymbol{\Sigma}_{\mathrm{lr}}=\operatorname{Cov}(\boldsymbol{\xi}_{\mathrm{lr},s})=\boldsymbol{\Phi}_{\mathcal{Q}}\boldsymbol{\Phi}_{\mathcal{Q}}^\top/d.
\end{equation}
The resulting step-wise covariance and perturbation are
\begin{equation}
\label{eq:lr_total_covariance}
\boldsymbol{\Sigma}^{\mathrm{tot}}_s=\frac{\boldsymbol{\Sigma}_s+\lambda_{\mathrm{LR}}\nu_s\boldsymbol{\Sigma}_{\mathrm{lr}}}{1+\lambda_{\mathrm{LR}}\nu_s},\qquad
\boldsymbol{\xi}_s\sim\mathcal{N}(\mathbf{0},\boldsymbol{\Sigma}^{\mathrm{tot}}_s).
\end{equation}
Setting $\lambda_{\mathrm{LR}}=0$ recovers the base covariance. The accumulated covariance and perturbation follow
\begin{equation}
\label{eq:lr_marginal_covariance}
\mathbf{V}^{\mathrm{tot}}_0=\mathbf{0},\qquad
\mathbf{V}^{\mathrm{tot}}_s=\alpha_s\mathbf{V}^{\mathrm{tot}}_{s-1}+\beta_s\boldsymbol{\Sigma}^{\mathrm{tot}}_s,
\end{equation}
\begin{equation}
\label{eq:lr_accumulated_perturbation}
\boldsymbol{\epsilon}_s\sim\mathcal{N}(\mathbf{0},\mathbf{V}^{\mathrm{tot}}_s).
\end{equation}
All forward and reverse expressions in the main text remain valid after the substitutions
\begin{equation}
\label{eq:lr_substitution}
\boldsymbol{\Sigma}_s\leftarrow\boldsymbol{\Sigma}^{\mathrm{tot}}_s,\qquad
\mathbf{V}_s\leftarrow\mathbf{V}^{\mathrm{tot}}_s.
\end{equation}
In particular, the posterior parameters use the composite covariances, and inference starts from
\begin{equation}
\label{eq:lr_terminal_state}
\mathbf{y}_S\sim\mathcal{N}(\boldsymbol{\mu}_{\mathcal{Q}},\mathbf{V}^{\mathrm{tot}}_S).
\end{equation}

\section{Training and Inference Algorithms}
\label{app:algorithms}

The algorithms use the base covariances $\boldsymbol{\Sigma}_s$ and $\mathbf{V}_s$. When Low-Rank Query Residual is enabled, these are replaced by their composite forms in Appendix~\ref{app:low_rank_derivation}.

\LinesNumbered
\SetAlgoLined
\SetAlgoLongEnd
\begin{algorithm}[ht]
\caption{Training process of QSDiff.}
\label{alg:qs_training}
\KwIn{$\mathcal{H}_{\mathrm{obs}},\mathcal{H}_{\mathcal{Q}},\mathcal{Q},\mathbf{y}_0,\boldsymbol{\mu}_{\mathcal{Q}},S,\pi_{\mathcal{Q}}$}
\KwOut{Optimized denoising network $f_\theta$.}
\Repeat{convergence}{
Sample $s\sim\operatorname{Uniform}(1,\ldots,S)$; construct $\{\boldsymbol{\Sigma}_r\}_{r=1}^{s}$ and $\mathbf{V}_s$ using Eqs.~(8) and (13); sample $\boldsymbol{\epsilon}_s\sim\mathcal{N}(\mathbf{0},\mathbf{V}_s)$ and obtain $\mathbf{y}_s$ from Eq.~(14)\;
Compute the full-query prediction using Eq.~(15); sample a non-empty Bernoulli mask and construct the subset inputs and prediction using Eqs.~(16)--(17)\;
Compute $\mathcal{L}=\mathcal{L}_{\mathrm{diff}}+\lambda_{\mathrm{cons}}\mathcal{L}_{\mathrm{cons}}$ using Eqs.~(23) and (18), then update $\theta$\;
}
\end{algorithm}

\begin{algorithm}[ht]
\caption{Inference process of QSDiff.}
\label{alg:qs_inference}
\KwIn{$\mathcal{H}_{\mathrm{obs}},\mathcal{H}_{\mathcal{Q}},\mathcal{Q},\boldsymbol{\mu}_{\mathcal{Q}},S,f_\theta$}
\KwOut{Forecast $\hat{\mathbf{y}}_{0,\mathcal{Q}}$.}
Construct $\{\boldsymbol{\Sigma}_s\}_{s=1}^{S}$ and $\mathbf{V}_S$ using Eqs.~(8) and (13); initialize $\mathbf{y}_S\sim\mathcal{N}(\boldsymbol{\mu}_{\mathcal{Q}},\mathbf{V}_S)$\;
\For{$s=S$ \KwTo $1$}{
Predict $\hat{\mathbf{y}}_{0,\mathcal{Q}}^{(s)}$ using Eq.~(15); compute the posterior parameters and reverse mean using Eqs.~(21)--(22)\;
Sample $\boldsymbol{\omega}_s\sim\mathcal{N}(\mathbf{0},\widetilde{\mathbf{V}}_s)$ if $s>1$, otherwise set $\boldsymbol{\omega}_s=\mathbf{0}$; set $\mathbf{y}_{s-1}=\widetilde{\boldsymbol{\mu}}_{\theta,s}+\boldsymbol{\omega}_s$\;
}
\Return{$\hat{\mathbf{y}}_{0,\mathcal{Q}}^{(1)}$}\;
\end{algorithm}

\section{Dataset Details}
\label{app:datasets}

Table~\ref{tab:dataset_stats} summarizes the four datasets. MIMIC and PhysioNet'12 contain sparse, asynchronous ICU measurements from the first 48 hours of stays \cite{johnson2016mimic,silva2012predicting}. HumanActivity records wearable motion measurements from five participants using sensors at the ankle, belt, and chest \cite{rubanova2019latent}. USHCN provides long-term station-level climate observations; we use the four-year subset from 1996 to 2000 \cite{menne2015long}.

\begin{table}[t]
\centering
\caption{Dataset statistics.}
\label{tab:dataset_stats}
\setlength{\tabcolsep}{2.5pt}
\renewcommand{\arraystretch}{1.0}
\footnotesize
\begin{tabular*}{\columnwidth}{@{\extracolsep{\fill}}lccccc@{}}
\toprule
Dataset & Domain & \#Seq. & \#Var. & Max Len. & Avg Obs. \\
\midrule
MIMIC & Healthcare & 21,250 & 96 & 96 & 144.6 \\
PhysioNet'12 & Healthcare & 11,981 & 36 & 47 & 308.6 \\
HumanActivity & Biomechanics & 1,359 & 12 & 131 & 362.2 \\
USHCN & Climate & 1,114 & 5 & 337 & 313.5 \\
\bottomrule
\end{tabular*}
\end{table}

\section{Experimental Details}
\label{app:experimental_details}

\subsection{Metrics}

For $K$ valid queries, let $y_{0,j}$ and $\hat y_{0,j}$ denote the target and point prediction. We use MSE and MAE for point forecasting, and CRPS, CRPS$_{\mathrm{sum}}$, ES, and QICE for probabilistic evaluation; lower values are better. MSE and MAE are
\begin{equation}
\mathrm{MSE}=\frac{1}{K}\sum_{j=1}^{K}(\hat y_{0,j}-y_{0,j})^2,\qquad
\mathrm{MAE}=\frac{1}{K}\sum_{j=1}^{K}|\hat y_{0,j}-y_{0,j}|.
\end{equation}
CRPS \cite{matheson1976scoring} compares the predictive CDF $F_j$ with the observation and is approximated from $N=25$ samples using the empirical CDF $\widehat F_j$:
\begin{equation}
\begin{aligned}
\mathrm{CRPS}(F_j,y_{0,j})
&= \int_{\mathbb{R}}
(F_j(z)-\mathbf{1}\{y_{0,j}\leq z\})^2\,\mathrm{d}z,\\
\widehat F_j(z)
&= \frac{1}{N}\sum_{n=1}^{N}
\mathbf{1}\{\hat y_{0,j}^{(n)}\leq z\}.
\end{aligned}
\end{equation}
For CRPS$_{\mathrm{sum}}$, let $\mathcal{T}_{\mathcal{Q}}$ be the distinct query timestamps and $\mathcal{I}_t=\{j:t_j^q=t\}$. Define $\hat z_t^{(n)}=\sum_{j\in\mathcal{I}_t}\hat y_{0,j}^{(n)}$ and $z_t=\sum_{j\in\mathcal{I}_t}y_{0,j}$; then
\begin{equation}
\mathrm{CRPS}_{\mathrm{sum}}=\frac{1}{|\mathcal{T}_{\mathcal{Q}}|}\sum_{t\in\mathcal{T}_{\mathcal{Q}}}\mathrm{CRPS}(F_{\mathrm{sum},t},z_t),
\end{equation}
where \(F_{\mathrm{sum},t}\) denotes the empirical CDF
constructed from \(\{\hat z_t^{(n)}\}_{n=1}^{N}\).

The Energy Score \cite{gneiting2007strictly} evaluates the joint distribution:
\begin{equation}
\mathrm{ES}=\frac{1}{N}\sum_{n=1}^{N}\|\hat{\mathbf{y}}_0^{(n)}-\mathbf{y}_0\|_2-\frac{1}{2N^2}\sum_{n=1}^{N}\sum_{m=1}^{N}\|\hat{\mathbf{y}}_0^{(n)}-\hat{\mathbf{y}}_0^{(m)}\|_2.
\end{equation}
QICE \cite{han2022card} measures marginal calibration using $M$ equal-probability intervals. Let $\widehat Q_j(\tau)$ be the empirical quantile; the interval coverage $r_m$ and QICE are
\begin{equation}
\begin{gathered}
r_m=\frac{1}{K}\sum_{j=1}^{K}\mathbf{1}\left\{\widehat Q_j\!\left(\frac{m-1}{M}\right)\leq y_{0,j}<\widehat Q_j\!\left(\frac{m}{M}\right)\right\},\\
\mathrm{QICE}=\frac{1}{M}\sum_{m=1}^{M}\left|r_m-\frac{1}{M}\right|.
\end{gathered}
\end{equation}

\subsection{Implementation Details}

All experiments use an NVIDIA GeForce RTX 4090 24GB GPU and identical data splits, observation windows, forecasting windows, and target locations. Regular-input methods use a unified grid with observation masks; irregular-input methods receive the original timestamps, values, and variable identities. For MIMIC and PhysioNet'12, the first 36 hours form the history and the next three observation timestamps within the subsequent 12 hours are predicted (72 half-hour intervals and 36 hourly intervals, respectively). HumanActivity uses 3000-ms history and a 300-ms forecast window. USHCN uses the first three years as history and predicts the next three timestamps in the fourth year.

All models use Adam \cite{kingma2014adam} for at most 200 epochs with early-stopping patience 10. Learning rates for HumanActivity, MIMIC, PhysioNet'12, and USHCN are $3\times10^{-4}$, $7\times10^{-4}$, $10^{-3}$, and $10^{-3}$, with batch sizes 2, 16, 32, and 32. QSDiff uses two encoder layers, one decoder layer, four attention heads, dropout 0.1, and $d_{\mathrm{model}}/d_{\mathrm{ff}}$ of 32/128, 64/256, 64/256, and 32/128. We set $R=3$, $(\rho_{\min},\rho_{\max})=(0.03,0.30)$, and $\lambda_{\mathrm{cons}}=0.10$; when enabled, the Low-Rank Query Residual uses $\lambda_{\mathrm{LR}}=0.10$ and $d=8$. Each experiment uses five random seeds. HyperIMTS-Gaussian uses the same frozen HyperIMTS checkpoint as QSDiff, adds no trainable parameters, and samples independently around its predictions using validation-set variable-wise residual variances.

\begin{table}[t]
\centering
\caption{Sensitivity to the deterministic prior on MIMIC. ``-'' indicates that point forecasting models do not provide probabilistic forecasts. Lower is better.}
\label{tab:prior_sensitivity}
\setlength{\tabcolsep}{1.5pt}
\renewcommand{\arraystretch}{1.0}
\footnotesize
\begin{tabular*}{\columnwidth}{@{\extracolsep{\fill}}lcc@{}}
\toprule
\textbf{Model} & \textbf{MSE} & \textbf{CRPS} \\
\midrule
APN & $0.4483 \pm 0.0006$ & $-$ \\
APN + QSDiff & $0.4419 \pm 0.0005$ & $0.3239 \pm 0.0009$ \\
\midrule
GraFITi & $0.4092 \pm 0.0118$ & $-$ \\
GraFITi + QSDiff & $0.3958 \pm 0.0054$ & $0.3224 \pm 0.0015$ \\
\midrule
HyperIMTS & $0.3900 \pm 0.0032$ & $-$ \\
HyperIMTS + QSDiff & $0.3863 \pm 0.0011$ & $0.2873 \pm 0.0033$ \\
\midrule
QSDiff w/o prior & $0.4324 \pm 0.0101$ & $0.3118 \pm 0.0021$ \\
\bottomrule
\end{tabular*}
\end{table}

\begin{table}[t]
\centering
\caption{Sensitivity to the number of forecast samples. Lower is better.}
\label{tab:sample_sensitivity}
\setlength{\tabcolsep}{1.5pt}
\renewcommand{\arraystretch}{1.0}
\footnotesize
\begin{tabular*}{\columnwidth}{@{\extracolsep{\fill}}lccc@{}}
\toprule
\textbf{Dataset} & \textbf{Samples} & \textbf{CRPS} & \textbf{CRPS}$_{\mathrm{sum}}$ \\
\midrule
\multirow{3}{*}{\textbf{HumanActivity}} & 25 & $0.0841 \pm 0.0018$ & $0.1680 \pm 0.0008$ \\
& 50 & $\second{0.0840 \pm 0.0014}$ & $\second{0.1678 \pm 0.0004}$ \\
& 100 & $\best{0.0840 \pm 0.0008}$ & $\best{0.1677 \pm 0.0002}$ \\
\midrule
\multirow{3}{*}{\textbf{MIMIC}} & 25 & $0.2873 \pm 0.0033$ & $0.7983 \pm 0.0086$ \\
& 50 & $\second{0.2822 \pm 0.0068}$ & $\second{0.7805 \pm 0.0120}$ \\
& 100 & $\best{0.2801 \pm 0.0073}$ & $\best{0.7758 \pm 0.0134}$ \\
\midrule
\multirow{3}{*}{\textbf{PhysioNet'12}} & 25 & $0.2676 \pm 0.0014$ & $1.0765 \pm 0.0340$ \\
& 50 & $\second{0.2672 \pm 0.0016}$ & $\second{1.0725 \pm 0.0304}$ \\
& 100 & $\best{0.2671 \pm 0.0013}$ & $\best{1.0700 \pm 0.0331}$ \\
\midrule
\multirow{3}{*}{\textbf{USHCN}} & 25 & $0.1797 \pm 0.0034$ & $0.1913 \pm 0.0038$ \\
& 50 & $\second{0.1784 \pm 0.0014}$ & $\second{0.1904 \pm 0.0016}$ \\
& 100 & $\best{0.1753 \pm 0.0016}$ & $\best{0.1874 \pm 0.0019}$ \\
\bottomrule
\end{tabular*}
\end{table}

\begin{table}[t]
\centering
\caption{Dataset-wise analysis of the Low-Rank Query Residual. $\mathrm{Mean}\,|r|$ denotes the training-set mean absolute cross-channel correlation; bold indicates the selected configuration. Lower is better.}
\label{tab:low_rank_ablation}
\setlength{\tabcolsep}{1.2pt}
\renewcommand{\arraystretch}{1.0}
\footnotesize
\begin{tabular*}{\columnwidth}{@{\extracolsep{\fill}}llccc@{}}
\toprule
\textbf{Dataset} & $\mathbf{Mean\,|r|}$ & \textbf{Setting} & \textbf{MSE} & \textbf{CRPS} \\
\midrule
\multirow{2}{*}{\textbf{HumanActivity}} & \multirow{2}{*}{0.1710} & w/o Low-Rank & $0.0416 \pm 0.0001$ & $0.0930 \pm 0.0021$ \\
& & \textbf{w/ Low-Rank} & $0.0412 \pm 0.0002$ & $0.0841 \pm 0.0018$ \\
\midrule
\multirow{2}{*}{\textbf{MIMIC}} & \multirow{2}{*}{0.0820} & \textbf{w/o Low-Rank} & $0.3863 \pm 0.0011$ & $0.2873 \pm 0.0033$ \\
& & w/ Low-Rank & $0.3954 \pm 0.0101$ & $0.3013 \pm 0.0072$ \\
\midrule
\multirow{2}{*}{\textbf{PhysioNet'12}} & \multirow{2}{*}{0.0830} & \textbf{w/o Low-Rank} & $0.2995 \pm 0.0003$ & $0.2676 \pm 0.0014$ \\
& & w/ Low-Rank & $0.2999 \pm 0.0004$ & $0.2759 \pm 0.0011$ \\
\midrule
\multirow{2}{*}{\textbf{USHCN}} & \multirow{2}{*}{0.3040} & w/o Low-Rank & $0.1819 \pm 0.0135$ & $0.1884 \pm 0.0104$ \\
& & \textbf{w/ Low-Rank} & $0.1711 \pm 0.0062$ & $0.1797 \pm 0.0034$ \\
\bottomrule
\end{tabular*}
\end{table}

\section{Additional Experiments and Analyses}
\label{app:additional_experiments}

\subsection{Sensitivity to the Deterministic Prior}

Table~\ref{tab:prior_sensitivity} varies the query-wise prior while keeping the diffusion architecture, structured noise, and training protocol unchanged. Compared with their deterministic counterparts, the APN-, GraFITi-, and HyperIMTS-based variants reduce MSE by 1.43\%, 3.27\%, and 0.95\%, respectively. Compared with the no-prior variant, the APN-based variant yields higher MSE and CRPS, while the GraFITi-based variant achieves lower MSE but higher CRPS. In contrast, the HyperIMTS-based variant achieves lower values on both metrics, with reductions of 10.66\% in MSE and 7.86\% in CRPS. These results suggest that the effect of prior guidance depends on the quality of the underlying deterministic forecaster, with HyperIMTS providing the most favorable overall results.

\subsection{Sensitivity to the Number of Forecast Samples}

Table~\ref{tab:sample_sensitivity} examines how the number of forecast samples affects probabilistic performance. Increasing the sample count from 25 to 100 generally reduces CRPS and CRPS$_{\mathrm{sum}}$, with clearer gains on MIMIC and USHCN and marginal changes on HumanActivity and PhysioNet'12. Overall, the benefits vary across datasets, while 25 samples offer a reasonable trade-off between evaluation reliability and inference cost.

\subsection{Analysis of the Low-Rank Query Residual}
\label{app:low_rank_analysis}

Table~\ref{tab:low_rank_ablation} examines the dataset-wise use of the Low-Rank Query Residual, enabled when training-set mean absolute cross-channel correlation is at least 0.15. The attention-based denoising network already models query interactions, while this component adds explicit shared cross-channel covariance. It is enabled for HumanActivity and USHCN, where it improves both MSE and CRPS. In MIMIC and PhysioNet'12, correlations are weaker and enabling it increases CRPS without consistent MSE gains. These results support using Low-Rank as an optional rather than universal component.

\end{document}